\documentclass{article}

\usepackage{arxiv}

\usepackage[utf8]{inputenc} 
\usepackage[T1]{fontenc}    
\usepackage{hyperref}       
\usepackage{url}            
\usepackage{booktabs}       
\usepackage{amsfonts}       
\usepackage{nicefrac}       
\usepackage{microtype}      
\usepackage{lipsum}		
\usepackage{graphicx}
\usepackage{amsmath}
\usepackage{amssymb}
\usepackage{array}
\usepackage{tabularx}
\usepackage{booktabs}
\usepackage[table]{xcolor}
\usepackage{makecell}
\usepackage{natbib}
\usepackage{doi}

\title{RFspkSSM: Spiking State Space Models for Efficient Radar Target Recognition}

\date{}	

\author{
    \href{https://orcid.org/0009-0005-3318-9756}
    {\includegraphics[scale=0.06]{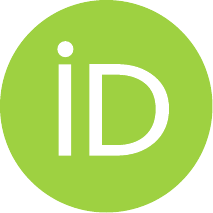}\hspace{1mm}
    Praval Gupta} \\
    Indian Institute of Technology Tirupati \\
    Tirupati, Andhra Pradesh, India \\
    \texttt{ee23b043@iittp.ac.in} \\
    \And
    \href{https://orcid.org/0000-0003-1558-9869}
    {\includegraphics[scale=0.06]{orcid.pdf}\hspace{1mm}
    Ayon Borthakur} \\
    Mehta Family School of Data Science and Artificial Intelligence \\
    Indian Institute of Technology Guwahati \\
    Guwahati, Assam, India \\
    \texttt{ayon.borthakur@iitg.ac.in} \\
}

\renewcommand{\headeright}{}
\renewcommand{\undertitle}{}
\renewcommand{\shorttitle}{}

\hypersetup{
pdftitle={A template for the arxiv style},
pdfsubject={q-bio.NC, q-bio.QM},
pdfauthor={David S.~Hippocampus, Elias D.~Striatum},
pdfkeywords={First keyword, Second keyword, More},
}

\begin{document}
\maketitle

\begin{abstract}
	Spiking neural networks and state-space models offer complementary approaches to efficient sequence processing, combining sparse event-driven computation with scalable long-range modelling without quadratic dependence on sequence length. Existing spiking state-space models focus largely on generic sequence modelling, with limited exploration in radar sensing and signal processing. We propose radar-oriented spiking state-space models (RFspkSSM), built around a second-order oscillatory spiking state-space model (OscSpikeSSM) that combines trainable neuronal parameterisations with stability-constrained oscillatory dynamics. For radar sensing, the core extends to structured point clouds, multi-view heatmaps, and radar-IMU representations spanning applications such as activity and gesture recognition, 3D human and hand pose estimation, and raw FMCW signal processing. Across ten benchmark datasets, RFspkSSM efficiently outperform baselines. More specifically, RFspkSSM attains 96.8\% accuracy in radar gesture recognition, reduces pose centre-distance error to 9.2\,cm ($3.41\times$ lower), uses up to $125\times$ fewer parameters for mmWave recognition, and achieves up to $3.6\times$ lower theoretical compute energy in radar signal processing. Our results show that RFspkSSM generalises across heterogeneous sequence and radar representations, combining strong task performance with efficient modelling that learns spectral processing from sequence data.
\end{abstract}


\section{Introduction}

Millimetre-wave radar has become an attractive sensing modality for human perception because it provides motion and geometric information while remaining robust to illumination and preserving greater privacy than camera-based sensing. Its use in gesture recognition, activity understanding, and pose estimation, however, requires models that can capture temporal dependencies while remaining suitable for continuously operating, resource-constrained systems. State-space models (SSMs) provide a natural framework for this setting. SSMs have emerged as scalable alternatives to attention-based sequence models by representing temporal dependencies via recurrent states while avoiding the quadratic dependence on sequence length of standard self-attention \citep{gu2022efficiently,smith2023simplified,gu2024mamba}. Oscillatory SSMs further introduce second-order dynamics that represent temporal information through both state amplitude and phase \citep{rusch2025linoss}, a potentially useful property for radar signals with inherent temporal and spectral structure.

Spiking neural networks (SNNs) provide a complementary approach based on sparse event-driven communication. Recent work has combined spiking neurons with state-space models for long-range sequence processing \citep{stan2024long,shen2025spikingssms,bal2025pspikessm}. Second-order
resonate-and-fire neurons additionally introduce frequency-selective oscillatory dynamics \citep{izhikevich2001resonate}, and recent spiking state-space models have demonstrated their effectiveness for long-sequence modelling \citep{agrawal2026a}. Presently, R\&F neurons, though, are expressive but require larger hardware footprints and fewer neurons per unit area compared to the LIF family of neurons. Moreover, these models have primarily been studied as general sequence architectures. Radar sensor-based applications introduce additional requirements arising from their spatial, geometric, and spectral structure.  Existing radar SNNs typically rely on first-order neuronal dynamics or operate on conventionally preprocessed range-Doppler and micro-Doppler representations \citep{liao2026frequency,tsang2021radar,safa2023radar}. This motivates a broader question: can oscillatory spiking state-space dynamics be utilised for numerous radar perception applications such as gesture recognition, activity tracking, pose estimation or signal processing?

We address this question with \emph{RFspkSSM}, a family of spiking state-space models for radar sensing built around \emph{OscSpikeSSM}, a second-order oscillatory spiking state-space model that combines trainable SiLIF/AdLIF-type neuronal dynamics \citep{Fabre2025SiLIFSS,yin2021adaptive} with LinOSS-inspired oscillatory state evolution \citep{rusch2025linoss}. The OscSpikeSSM core couples stable temporal dynamics with sparse spike-based communication. We adapt this core to heterogeneous radar modalities and to frequency-selective processing of raw FMCW measurements. Conventional FMCW radar pipelines typically construct range-Doppler representations via fixed spectral transforms \citep{mueller2023aircraft}; our formulation instead incorporates oscillatory spiking state-space dynamics into the radar processing pipeline. We evaluate the resulting RFspkSSM family across long-range time-series classification and diverse radar perception tasks, including benchmarks from the UEA archive \citep{bagnall2018uea} and mmWave datasets spanning point-cloud, multi-view, radar-IMU, and range-Doppler sensing
\citep{liao2026frequency,rahman2024mmvr,lv2025egohand,lien2016soli}. Our core contributions include: 
(1) RFspkSSM, a family of radar-oriented spiking state-space models
built around OscSpikeSSM, a second-order oscillatory spiking core with stability-constrained underdamped dynamics, subtractive state reset, and
spike-coupled feedback; 
(2) Radar-specific RFspkSSM architectures for mmWave activity and
gesture recognition, multi-view 3D human pose estimation, radar-IMU hand pose
estimation, and online radar gesture classification;
(3) a frequency-selective oscillatory front end for raw FMCW radar,
where trainable spiking state-space dynamics replace conventional range and
Doppler FFT processing for radar gesture recognition and classification;
(4) a comprehensive empirical evaluation of RFspkSSM against
spiking, state-space, and radar-specific baselines, together with ablations on
the oscillatory dynamics, spike reset, and task-specific model components.

\section{Related Works}
\label{sec:related_work}

\textbf{Radar Sensing and Deep Learning:} Learning-based radar sensing has evolved from CNN-based processing toward attention, Transformer, and state-space architectures for structured spatial and temporal modelling. Early works demonstrated RF-based 3D human pose estimation \citep{zhao2018rfbased} and CNN-based skeletal reconstruction from mmWave radar \citep{sengupta2020mmpose}, while HuPR introduced attention-based multi-scale feature fusion for radar pose estimation \citep{lee2023hupr}. More recent approaches use transformers for end-to-end radar sensing \citep{zheng2024radarformer} and cross-view 3D human pose estimation \citep{kato2025raptr}, while mmEgoHand combines mmWave radar with inertial measurements for hand pose and gesture estimation \citep{lv2025egohand}. RFMamba further introduces state-space modelling to RF perception through frequency-aware spatio-temporal processing of long RF sequences \citep{zhang2025rfmamba}. However, these approaches rely on dense CNN, transformer, or continuous-valued SSM backbones and do not unify spike-based state-space dynamics with structured radar representations and learnable FMCW spectral processing.

\textbf{State-Space and Oscillatory Sequence Models:} Structured state-space models enable scalable long-range sequence modelling through recurrent state dynamics with efficient parallel training. S4 introduced continuous state-space layers \citep{gu2022efficiently}, followed by simplified formulations such as S5 \citep{smith2023simplified} and the Linear Recurrent Unit (LRU) \citep{orvieto2023lru}. Mamba further introduced input-dependent selective dynamics with an efficient scan implementation \citep{gu2024mamba}. In parallel, oscillatory sequence models such as coRNN and UnICORNN employ second-order recurrent dynamics to preserve information over long temporal horizons \citep{rusch2021coupled,rusch2021unicornn}, while LinOSS incorporates stable oscillatory dynamics directly into a linear state-space formulation \citep{rusch2025linoss}.

\textbf{Spiking Neural Networks and Spiking State-Space Models:} SNNs represent temporal information through discrete spike events, most
commonly using integrate-and-fire or leaky integrate-and-fire neuronal dynamics. Resonate-and-fire neurons extend this formulation with subthreshold oscillations and frequency-selective responses \citep{izhikevich2001resonate}. Recent work has connected spiking dynamics with state-space modelling through learnable multi-state neuronal transitions \citep{Fabre2025SiLIFSS} and long-range spiking sequence models \citep{stan2024long}. SpikingSSMs combines spiking dynamics with structured SSMs using surrogate dynamics for parallel training \citep{shen2025spikingssms}, while P-SpikeSSM employs probabilistic spike generation for parallelizable long-range modelling \citep{bal2025pspikessm}. Second-order resonate-and-fire dynamics have also recently been incorporated into spiking SSMs for long time-series modelling and signal-processing tasks \citep{agrawal2026a}. Separately, SNNs have been explored for radar gesture and activity recognition \citep{tsang2021radar,safa2023radar,liao2026frequency}, but typically rely on first-order neuronal dynamics or precomputed range-Doppler and micro-Doppler representations. In contrast, RFspkSSM extends spiking state-space dynamics across structured radar perception and raw FMCW processing, supporting point-cloud, multi-view, radar-IMU, and streaming inputs while also providing a frequency-selective alternative to conventional range and Doppler FFT processing. SiLIF and AdLIF introduce trainable neuronal timescales and spike-dependent adaptation \citep{Fabre2025SiLIFSS}. However, their integration with constrained oscillatory state-space dynamics remains less explored, particularly for radar sensing. Resonate-and-fire models provide frequency-selective dynamics but can require more complex neuron circuits than conventional LIF implementations \citep{le2023resonate}. This motivates an oscillatory spiking SSM that retains LIF-inspired neuronal parameterisation while offering potential for efficient implementation on neuromorphic analog hardware, such as Pulsar. Moreover, radar provides a potentially privacy-preserving sensing modality, but its applications involve distinct spatial, temporal, and spectral representations that cannot be adequately addressed by a single generic architecture. These requirements motivate the development of a shared oscillatory spiking core with task-specific adaptations for radar recognition, pose estimation, and signal processing.




\section{Methods}

\subsection{Oscillatory Spiking State-Space Model (OscSpikeSSM)}
\label{sec:oscspikessm}

We develop an oscillatory spiking state-space model, referred to as \textit{OscSpikeSSM}, by combining the trainable neuronal parameterisation of
SiLIF/AdLIF-type spiking models \citep{Fabre2025SiLIFSS} with the second-order oscillatory dynamics of LinOSS \citep{rusch2025linoss}. The two models contribute different parts of the formulation. SiLIF/AdLIF provides heterogeneous, trainable temporal rates; spike-dependent adaptation and reset; and threshold-based spike communication between layers. LinOSS provides a second-order latent state in which temporal information is represented through damped oscillatory trajectories. We couple these two components through a constrained state-space parameterisation that keeps every hidden mode in the underdamped regime while retaining a binary spiking interface.

\textbf{Motivation and Design Rationale:} Our main goal is not only to optimise for long generic sequence benchmarks, but also to account for the temporal and spectral structure encountered in radar sensing. First-order spiking dynamics can lose information through exponential membrane decay \citep{stan2024long}, whereas second-order oscillatory states preserve information through oscillatory evolution, making them suitable for periodic motion, resonant responses, and temporally structured radar measurements \citep{rusch2025linoss}. Direct resonate-and-fire dynamics, however, can exhibit divergent membrane responses, excessive spiking, and reset-induced disruption of oscillations \citep{higuchi2024balanced}. Such uncontrolled dynamics can increase spike activity and state variability, making hardware implementation more difficult for resource-constrained radar sensing systems \citep{arsalan2022radarsnn}. We therefore combine stability-constrained oscillatory dynamics with trainable neuronal parameters, subtractive reset, and spike-dependent feedback to obtain long-lived but bounded state evolution. The resulting OscSpikeSSM combines bounded oscillatory memory with sparse spike-based communication to capture radar-specific temporal and spectral structure while remaining suitable for resource-constrained implementations. This approach also makes it amenable for potential implementation in analog spiking networks\citep{Masry24, Moradi2017}.

\textbf{Trainable Neuronal Parameterization:} For an input sequence $\mathbf{x}_{1:T}$, with $\mathbf{x}_t\in\mathbb{R}^{d}$, each timestep is first projected to the hidden dimension as $\mathbf{I}_t=\mathbf{W}_{\mathrm{in}}\mathbf{x}_t+\mathbf{b}_{\mathrm{in}}$, where $\mathbf{W}_{\mathrm{in}}\in\mathbb{R}^{h\times d}$, $\mathbf{b}_{\mathrm{in}}\in\mathbb{R}^{h}$, and $\mathbf{I}_t\in\mathbb{R}^{h}$ denotes the input current supplied to the state-space dynamics. This is followed by batch or layer normalisation. Following the SiLIF/AdLIF parameterization, the temporal rates and integration step $\lambda_{\alpha},\lambda_{\beta},\Delta t\in\mathbb{R}^{h}$ are learned independently for each hidden unit in the log domain as $\lambda_{\alpha}=\exp(\lambda_{\alpha,\log})$, $\lambda_{\beta}=\exp(\lambda_{\beta,\log})$, and $\Delta t=\exp(\Delta t_{\log})$. This parameterisation ensures that the decay rates and timestep remain positive during training. We additionally retain two AdLIF-inspired coupling parameters, $\mathbf{a},\mathbf{b}\in\mathbb{R}^{h}$, which control the restoring dynamics and spike-dependent feedback, respectively. In the implementation, they are bounded during the forward pass as $a_i\in[0,1]$ and $b_i\in[0,2]$. The resulting layer, therefore, inherits heterogeneous neuronal timescales and spike-dependent regulation from the SiLIF/AdLIF formulation rather than using a single shared decay constant.

\textbf{LinOSS-inspired second-order state space:} Following the oscillator-based state-space formulation of LinOSS \citep{rusch2025linoss}, each hidden unit maintains two continuous variables, $\mathbf{u}(t),\mathbf{v}(t)\in\mathbb{R}^{h}$. Before introducing the spiking terms, their continuous-time dynamics can be written as \(\mathbf{u}'(t)=\mathbf{v}(t),\; \mathbf{v}'(t)=-c\mathbf{v}(t)-k\mathbf{u}(t)+B\mathbf{I}(t)\) where $\mathbf{u}(t),\mathbf{v}(t)\in\mathbb{R}^{h}$ are the position-like and velocity-like states, respectively, $c,k,B\in\mathbb{R}^{h}$ denote the per hidden unit damping, restoring, and input-coupling coefficients, and $\mathbf{I}(t)\in\mathbb{R}^{h}$ denotes the projected input supplied to the state-space layer. The continuous state-space system is
\(
\left[\begin{smallmatrix}
\mathbf{u}'(t)\\
\mathbf{v}'(t)
\end{smallmatrix}\right]
=
\left[\begin{smallmatrix}
\mathbf{0} & \mathbf{I}\\
-\mathbf{K} & -\mathbf{C}
\end{smallmatrix}\right]
\left[\begin{smallmatrix}
\mathbf{u}(t)\\
\mathbf{v}(t)
\end{smallmatrix}\right]
+
\left[\begin{smallmatrix}
\mathbf{0}\\
\mathbf{B}
\end{smallmatrix}\right]
\mathbf{I}(t)
\)
with $\mathbf{C}=\mathrm{diag}(c)\in\mathbb{R}^{h\times h}$, $\mathbf{K}=\mathrm{diag}(k)\in\mathbb{R}^{h\times h}$, and $\mathbf{B}=\mathrm{diag}(B)\in\mathbb{R}^{h\times h}$, while $\mathbf{I}\in\mathbb{R}^{h\times h}$ denotes the identity matrix. The hidden modes evolve independently after the learned input projection, giving a structured second-order recurrence rather than a dense recurrent hidden-to-hidden transformation. This is the part of the model inherited from the oscillatory state-space formulation of LinOSS.

\textbf{Coupling the spiking and oscillatory parameterisations:} The SiLIF/AdLIF parameters are mapped to the oscillator coefficients $c,B,R\in\mathbb{R}^{h}$ as $c=\lambda_{\alpha}+\lambda_{\beta}$, $B=\lambda_{\alpha}\lambda_{\beta}$, and $R=\lambda_{\alpha}\lambda_{\beta}b$. The restoring coefficient $k\in\mathbb{R}^{h}$ is constrained through the oscillation-safe parameterization as $k_{\mathrm{raw}}=\lambda_{\alpha}\lambda_{\beta}(1+a)$ and $k=\max\left(k_{\mathrm{raw}},\frac{c^{2}}{4}+\epsilon\right)$. Here, the maximum is applied element-wise and $\epsilon>0$ prevents the dynamics from reaching the critically damped boundary. For an individual hidden mode, the homogeneous continuous-time dynamics are obtained by setting the input term to zero, giving $u'(t)=v(t)$ and $v'(t)=-cv(t)-ku(t)$. Eliminating $v(t)$ yields the second-order differential equation $u''(t)+cu'(t)+ku(t)=0$. Assuming an exponential solution of the form $u(t)=e^{rt}$, gives $r^{2}+cr+k=0$ with eigenvalues \(r=-\frac{c}{2}\pm j\sqrt{k-\frac{c^2}{4}}\). Since $c>0$ and the parameterisation enforces $k>c^{2}/4$, each mode has a negative real part and a non-zero imaginary component. The imposed lower bound on $k$ therefore keeps the underlying continuous-time dynamics in a stable underdamped regime.

\textbf{Oscillatory state dynamics and Discretisation:} Building on the damped second-order oscillator above, we incorporate spike-dependent feedback into the state evolution. For each hidden mode, the resulting continuous-time dynamics are \(u'(t)=v(t),\; v'(t)=-c\,v(t)-k\,u(t)+B\,I(t)-R\,s(t)\). The additional term $-R\,s(t)$ feeds the emitted spike $s(t)\in\{0,1\}$ back into the oscillator dynamics, so that a firing event influences the subsequent evolution of the latent state. We discretise the spike-coupled oscillator using a damped IMEX scheme \citep{rusch2025linoss}, with implicit damping and explicit restoring, input, and spike-dependent terms. Subtractive reset acts directly on the position-like state; full update equations are given in Appendix \ref{sssec:app:discrete}.

\textbf{Spike generation and layer interface:} After the state update, the position-like state is converted into a binary spike vector $\mathbf{s}_t\in\{0,1\}^{h}$ according to \(\mathbf{s}_t = H(\mathbf{u}_t-\theta)\) where $H(\cdot)$ denotes the Heaviside step function and $\theta$ is the firing threshold. Since the threshold operation is non-differentiable, surrogate gradients are used during backpropagation while retaining hard binary spikes in the forward pass \citep{neftci2019surrogate}. The implementation uses boxcar and multi-Gaussian surrogate functions \citep{bittar2022surrogate,yin2021adaptive} to provide gradients around the firing threshold. The choice of surrogate affects only gradient propagation; the forward spike generation remains governed by the hard threshold. For stacked OscSpikeSSM layers, the spike sequence produced by one layer forms the input to the next. In the bidirectional setting, the layer processes the sequence in both temporal directions; the reverse output is restored to its original order and concatenated with the forward spike representation, yielding an output dimension of $2h$ rather than $h$.

\begin{figure}[t]
    \centering
    \includegraphics[
        width=\linewidth,
        keepaspectratio
    ]{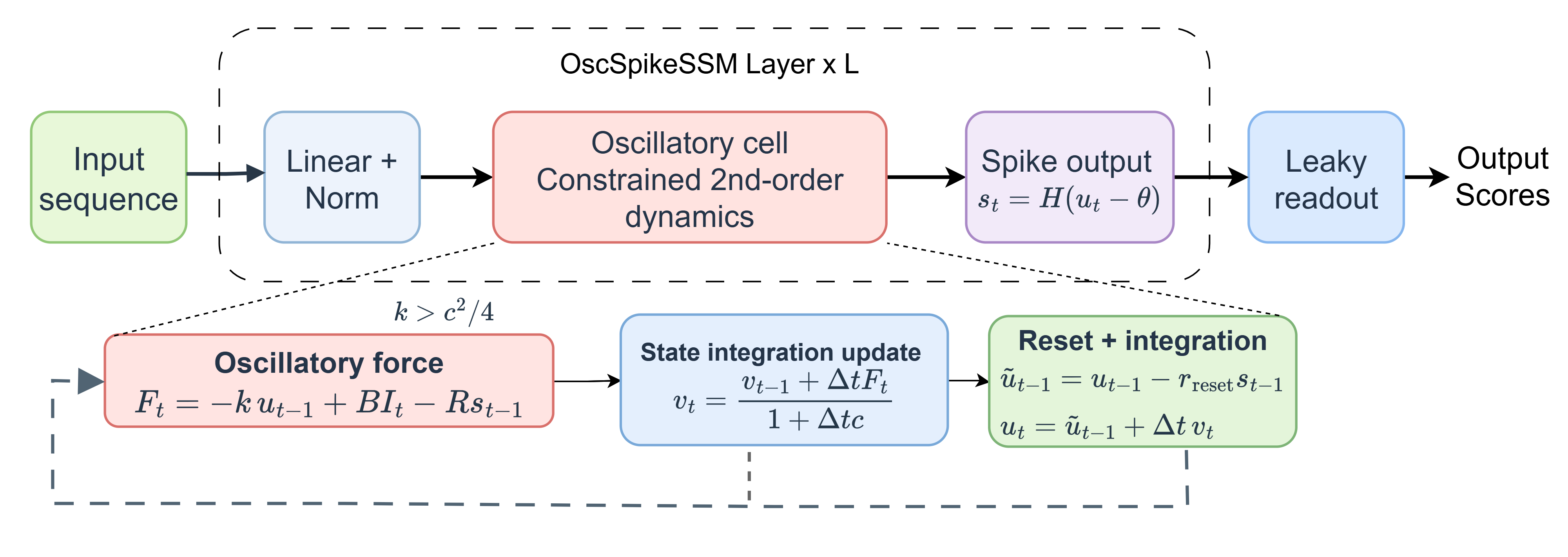}

    \caption{Architecture and computational flow of OscSpikeSSM. Each layer combines linear projection, constrained second-order oscillatory dynamics, and spike generation. The oscillatory cell incorporates spike-dependent feedback, damped state integration, and subtractive reset. The stacked layers are followed by a leaky readout for prediction.}

    \label{fig:oscspikessm_architecture}
\end{figure}

\begin{figure*}[t]
    \centering

    \includegraphics[width=0.76\textwidth]{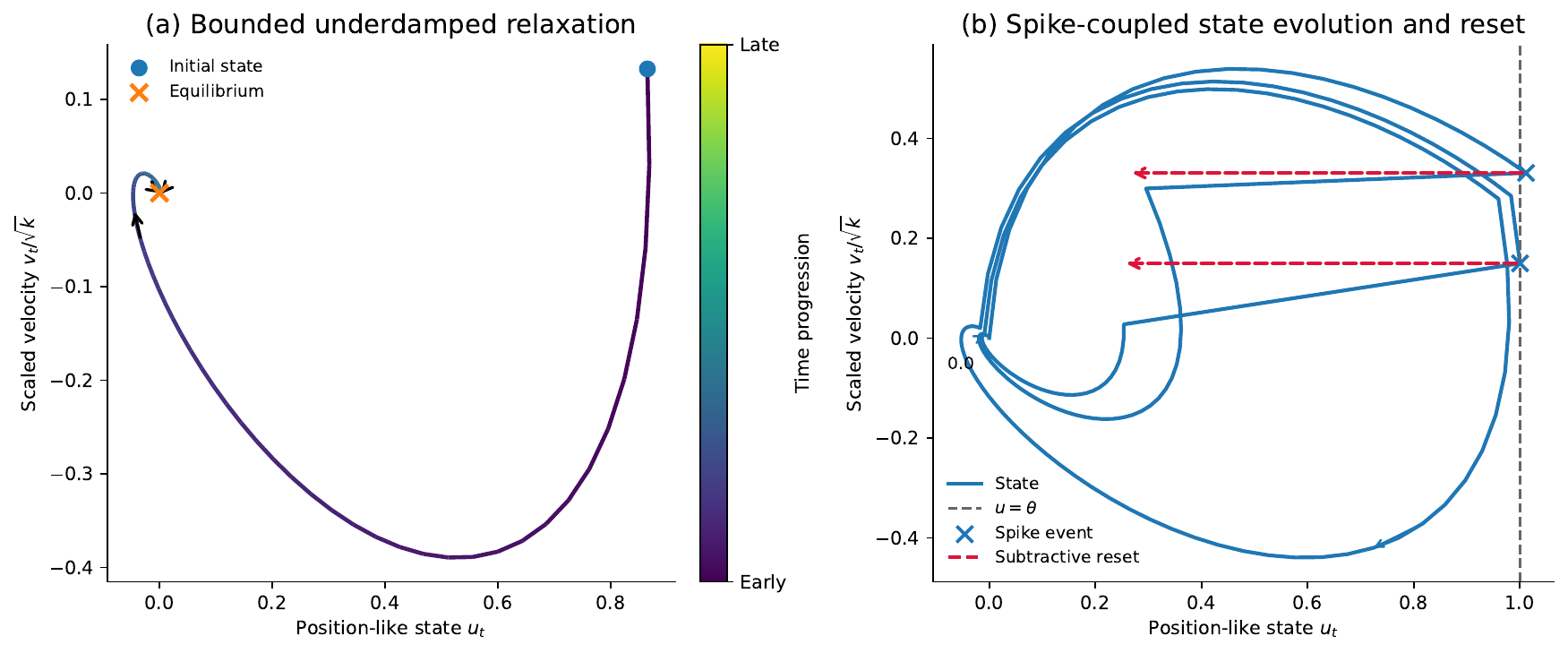}

    \caption{
    Phase-space dynamics of OscSpikeSSM. The free second-order state exhibits
    bounded underdamped relaxation toward equilibrium, while spike-coupled
    dynamics preserve the velocity-like state across subtractive resets and
    retain the oscillatory trajectory.
    }
    \label{fig:oscspikessm_phase_dynamics}

    \vspace{-4mm}
\end{figure*}

\textbf{Phase-Space Dynamics:} Figure~\ref{fig:oscspikessm_phase_dynamics} illustrates two key properties of OscSpikeSSM. The free-state trajectory remains bounded and decays toward equilibrium, showing how the second-order dynamics preserve oscillatory structure while remaining stable. When spikes are introduced, the reset acts only on the position-like state, while the velocity-like state is retained and continues to shape the subsequent trajectory. This coupling between oscillatory state evolution and spike-dependent regulation distinguishes OscSpikeSSM from first-order membrane dynamics and allows temporal information to persist across firing events.

\textbf{Radar Input Representations:} The RFspkSSM models demonstrate robust performance across a wide range of radar representations depending on the task and/or the availability of publicly available data formats. More specifically, AOPHand, mmFiT, and MMActivity use radar-derived point clouds, Google Soli uses preprocessed range-Doppler frames, MMVR uses dual-view radar heatmaps, and EgoHands uses synchronised radar and IMU sequences. In contrast, RF-SpecSpkSSM processes raw FMCW ADC samples before conventional range-Doppler transformation. Only basic signal conditioning is retained, while the range and Doppler FFTs are replaced by the proposed RF-SpecSpkSSM spectral front end, as illustrated in Figure~\ref{fig:rf_specspkssm_pipeline}.
The dataset-specific input representations and preprocessing requirements are further detailed in Table~\ref{tab:radar_input_preprocessing} of the Appendix.\ref{ssec:results}.


\section{Methods}

\subsection{Long range classification}

We begin by evaluating the proposed core spiking SSM for long-sequence classification using EigenWorms, EthanolConcentration, and MotorImagery datasets. The input sequence is processed directly by the OscSpikeSSM core and the classification readout.  The full architectural specifics and implementation details are provided in Appendix \ref{ssec:app:longclassify}. Although the main focus of this work is on developing FMCW radar-specific spiking SSM architecture, from Table \ref{tab:long_range_classify} we notice that our design (OscSpkSSM) outperforms (57.8\%) the other spiking SSM designs, P-SpikeSSM and SpikingSSM \citep{bal2025pspikessm, shen2025spikingssms}(56.3\% and 54.3\% respectively). Above all, OscSpkSSM achieves this without heavy nonlinearities such as GELU/GLU, unlike P-SpikeSSM and SpikingSSM.

\subsection{mmWave sensing with OscSpkSSM}

To examine the behaviour of the point-cloud variant of the OscSpkSSM family across different mmWave recognition tasks, we evaluate \emph{mm-OscSpikeSSM} on the publicly available AOPHand, mmFiT, and MMActivity datasets \citep{zafar2023aophand,tiwari2021mmwave,singh2019radhar}. The three datasets cover hand-gesture, fitness-activity, and human-activity recognition, respectively, and differ considerably in class structure and sample availability. mm-OscSpikeSSM uses a common mmWave point-cloud representation and the shared OscSpikeSSM temporal core, while adapting only the spatial and temporal configurations to each task. We further evaluate the proposed OscSpikeSSM core on the Google Soli dataset \citep{lien2016soli} to study its behaviour on short radar sequences with fine-grained dynamic gestures. These evaluations, therefore, test whether the same OscSpikeSSM design can generalise across heterogeneous mmWave sensing settings without introducing a task-specific sensing backbone. Please refer to Appendix \ref{ssec:app:mmwave} for a detailed explanation of architecture and evaluation protocols.

We compare mm-OscSpikeSSM against the mmWave recognition baselines reported by \citet{liao2026frequency}, which span feed-forward, convolutional, recurrent, hybrid, and spiking models under the same four-frame, $64$-point representation. Using top-1 accuracy as the primary metric, Table~\ref{tab:mmwave_pointcloud_results} shows that mm-OscSpikeSSM achieves the best results on mmFiT and MMActivity, while remaining within $0.60$ percentage points of the best AOPHand result. It also attains the highest average accuracy (86.72\%) with only $0.14$--$0.26$M parameters, corresponding to roughly $68$--$126\times$ fewer parameters than SpikingResFormer. These results are consistent with the lightweight frame-level spatial encoder and OscSpikeSSM dynamics providing temporal integration without a large spiking convolutional backbone. Table~\ref{tab:mmwave_efficiency} shows that, compared with SpikingResFormer, mm-OscSpikeSSM reduces model memory by approximately $68$--$96\times$ and full-test inference time by $12$--$14\times$. On mmFiT, theoretical energy is reduced by $1.41\times$, whereas AOPHand incurs a $1.50\times$ energy tradeoff despite substantially lower memory usage and inference latency. {We further examine the contribution of the individual OscSpikeSSM components through ablations on AOPHand (Table~\ref{tab:aophand_core_ablation} in the Appendix~\ref{ssec:app:mmwave}).
Removing the underdamping constraint reduces accuracy from 92.14\% to 91.43\%, while disabling spike-dependent feedback and subtractive reset reduces it to 90.98\% and 90.27\%, respectively. These results indicate that all three components contribute to recognition performance, with subtractive reset showing the largest individual effect.

\begin{table}[t]
\centering
\caption{Performance on AOPHand, mmFiT,
and MMActivity datasets (refer Table~\ref{tab:mmwave_sensing_results} for extended version). Reference results are reported as mean $\pm$ standard
deviation over three runs, while our results are reported over five runs with different seeds. Text in bold and underlined denotes the first- and second-best accuracies and the smallest and second-smallest SNN models. }
\label{tab:mmwave_pointcloud_results}
\vspace{2.2mm}

\scriptsize
\setlength{\tabcolsep}{3.5pt}
\renewcommand{\arraystretch}{1.10}

\setlength{\aboverulesep}{0pt}
\setlength{\belowrulesep}{0pt}

\makebox[\textwidth][l]{%
\begin{tabularx}{\textwidth}{
@{}
>{\raggedright\arraybackslash}p{0.18\textwidth}
*{6}{>{\centering\arraybackslash}X}
!{\vrule width 0.4pt}
>{\centering\arraybackslash}X
@{}
}
\toprule
& \multicolumn{2}{c}{\textbf{AOPHand}}
& \multicolumn{2}{c}{\textbf{mmFiT}}
& \multicolumn{2}{c}{\textbf{MMActivity}}
& \multicolumn{1}{c}{} \\

\cmidrule(lr){2-3}
\cmidrule(lr){4-5}
\cmidrule(l){6-7}

\textbf{Baseline}
& \textbf{Accuracy (\%)}
& \textbf{Params (M)}
& \textbf{Accuracy (\%)}
& \textbf{Params (M)}
& \textbf{Accuracy (\%)}
& \multicolumn{1}{c}{\textbf{Params (M)}}
& \multicolumn{1}{c}{\textbf{Avg}} \\
\midrule

VGG9
& $74.39_{\pm0.61}$ & 31.603
& $69.36_{\pm2.15}$ & 31.605
& $70.00_{\pm4.33}$ & 31.601
& 71.25 \\

ResNet18
& $72.47_{\pm1.30}$ & 11.173
& $71.94_{\pm1.29}$ & 11.174
& $61.67_{\pm6.29}$ & 11.173
& 68.69 \\

ResNet101
& $69.70_{\pm0.72}$ & 42.506
& $72.64_{\pm0.25}$ & 42.508
& $64.17_{\pm1.44}$ & 42.504
& 68.84 \\

\midrule

MS-ResNet50
& $89.51_{\pm0.69}$ & 23.514
& $85.41_{\pm0.83}$ & 23.516
& $67.50_{\pm4.33}$ & 23.512
& 80.81 \\

SpikFormer
& $91.29_{\pm1.58}$ & 2.566
& $83.58_{\pm0.52}$ & 2.567
& $\underline{75.83_{\pm1.44}}$ & 2.566
& \underline{83.57} \\

\mbox{SpikingResFormer}
& $\mathbf{92.74_{\pm0.64}}$ & 17.310
& $\underline{86.38_{\pm0.74}}$ & 17.310
& $65.83_{\pm3.82}$ & 17.309
& 81.65 \rule[-1.0ex]{0pt}{3.8ex} \\

\addlinespace[0.5pt]
\midrule

\mbox{mm-OscSpikeSSM}\rule[-0.8ex]{0pt}{3.2ex}
& $\underline{92.14_{\pm0.32}}$ & \textbf{0.182}$_{\scriptscriptstyle\downarrow\,95.11\times}$
& $\mathbf{90.02_{\pm0.52}}$ & \textbf{0.255}$_{\scriptscriptstyle\downarrow\,67.88\times}$
& $\mathbf{78.00_{\pm1.87}}$ & \textbf{0.138}$_{\scriptscriptstyle\downarrow\,125.42\times}$
& \textbf{86.72} \\

\addlinespace[0.5pt]

\bottomrule
\end{tabularx}%
}
\end{table}

\begin{table}[t]
\centering
\caption{Efficiency comparison on AOPHand and mmFiT using the metrics and inference protocols defined in Appendix~\ref{ssec:app:efficiency_metrics}. Subscripts report the relative change with respect to SpikingResFormer, with $\downarrow$/$\uparrow$ denoting lower/higher values.}
\label{tab:mmwave_efficiency}
\scriptsize
\setlength{\tabcolsep}{3.5pt}
\renewcommand{\arraystretch}{1.12}
\begin{tabular}{lccc ccc}
\toprule
& \multicolumn{3}{c}{\textbf{AOPHand}}
& \multicolumn{3}{c}{\textbf{mmFiT}} \\
\cmidrule(lr){2-4} \cmidrule(lr){5-7}
\textbf{Model}
& \shortstack{\textbf{Memory} \\(MiB)}
& \shortstack{\textbf{Energy} \\($\mu$J/sample)}
& \shortstack{\textbf{Wall Clock} \\(s)}
& \shortstack{\textbf{Memory} \\(MiB)}
& \shortstack{\textbf{Energy} \\($\mu$J/sample)}
& \shortstack{\textbf{Wall Clock} \\(s)} \\
\midrule
SpikingResFormer
& 66.23
& 435.84
& 7.95 $\pm$ 0.15
& 66.23
& 372.92
& 9.69 $\pm$ 0.09 \\

mm-OscSpikeSSM
& 0.69$_{\scriptscriptstyle\downarrow\,95.98\times}$
& 654.93$_{\scriptscriptstyle\uparrow\,1.50\times}$
& 0.67 $\pm$ 0.02$_{\scriptscriptstyle\downarrow\,11.86\times}$
& 0.97$_{\scriptscriptstyle\downarrow\,68.27\times}$
& 263.63$_{\scriptscriptstyle\downarrow\,1.41\times}$
& 0.69 $\pm$ 0.03$_{\scriptscriptstyle\downarrow\,14.04\times}$ \\
\bottomrule
\end{tabular}
\end{table}

\begin{table}[t]
\centering
\caption{Gesture-recognition performance on the Google Soli dataset. For Soli-OscSpikeSSM, accuracy is reported as mean $\pm$ standard deviation over five training runs with different seeds. Computational efficiency metrics and inference protocols are defined in Appendix~\ref{ssec:app:efficiency_metrics}. Subscripts report the relative change with respect to SRNN, with $\downarrow$/$\uparrow$ denoting lower/higher values.}
\label{tab:soli_efficiency}
\small
\setlength{\tabcolsep}{1pt}
\renewcommand{\arraystretch}{1.12}
\begin{tabular}{lcccc}
\toprule
\textbf{Model} &
\textbf{Sequence Acc. (\%)} &
\textbf{Model Memory (MiB)} &
\textbf{Inference (ms/sample)} &
\textbf{Energy ($\mu$}J/sample) \\
\midrule
SRNN 
& 91.9
& 4.0
& 13.7
& 97.5 \\

Soli-OscSpikeSSM
& $96.8 \pm 0.3$
& 1.3$_{\scriptscriptstyle\downarrow\,3.0\times}$
& 8.5$_{\scriptscriptstyle\downarrow\,1.6\times}$
& 48.4$_{\scriptscriptstyle\downarrow\,2.0\times}$ \\
\bottomrule
\end{tabular}
\end{table}












For Google Soli, each gesture is represented as a $40$-frame range-Doppler sequence and processed using two stacked OscSpikeSSM layers followed by a leaky temporal readout. Unlike the reference SRNN, which relies on recurrent LIF/ALIF dynamics \citep{yin2021adaptive}, temporal memory is carried by the OscSpikeSSM dynamics while sparse spikes provide the inter-layer representation. The full architectural specifics and implementation details are provided in Appendix~\ref{ssec:app:soli}. Table~\ref{tab:soli_efficiency} shows that Soli-OscSpikeSSM improves sequence accuracy over SRNN by $4.9$ percentage points while using $3.0\times$ less model memory, $1.61\times$ lower inference time, and $2.0\times$ lower theoretical energy. These gains are consistent with the compact OscSpikeSSM temporal backbone, which conveys sequence information via oscillatory state dynamics while retaining sparse, spike-based communication.

Table~\ref{tab:matched_core_comparison} presents the architecture-matched comparison of OscSpikeSSM with P-SpikeSSM, LinOSS, and SH$^2$RFSSM across radar recognition datasets. The matched models replace the OscSpikeSSM temporal core while retaining the surrounding architecture and training protocol, with comparable parameter and state budgets. OscSpikeSSM achieves the highest average accuracy of 89.24\%, compared with 85.64\% for LinOSS, 82.94\% for P-SpikeSSM, and 88.40\% for SH$^2$RFSSM. Since our primary focus is on advancing LIF-family-based spiking SSMs and P-SpikeSSM consistently underperforms OscSpikeSSM, falling below radar-specific models such as SpikingResFormer on average. Nevertheless, P-SpikeSSM achieves a higher average accuracy than SpikingSSM on the long-range benchmarks (56.3\% versus 54.3\%, Table~\ref{tab:long_range_classify}), motivating its selection as the spiking SSM baseline for further radar analysis.

\begin{table}[t]
\centering

\caption{Comparison of architecture-matched
spiking state-space models on AOPHand, mmFiT,
MMActivity, and Google Soli. Accuracy is reported
as mean $\pm$ standard deviation across training
runs, and model size is measured in millions of
parameters.}
\label{tab:matched_core_comparison}

\scriptsize
\setlength{\tabcolsep}{3pt}
\renewcommand{\arraystretch}{1.15}

\begin{tabularx}{\textwidth}{
@{}
>{\raggedright\arraybackslash}p{0.20\textwidth}
*{9}{>{\centering\arraybackslash}X}
@{}
}
\toprule

& \multicolumn{2}{c}{\textbf{AOPHand}}
& \multicolumn{2}{c}{\textbf{mmFiT}}
& \multicolumn{2}{c}{\textbf{MMActivity}}
& \multicolumn{2}{c}{\textbf{Google Soli}}
& \textbf{Avg.} \\

\cmidrule(lr){2-3}
\cmidrule(lr){4-5}
\cmidrule(lr){6-7}
\cmidrule(lr){8-9}
\cmidrule(l){10-10}

\textbf{Model}
& \makecell{\textbf{Acc.}\\\textbf{(\%)}}
& \makecell{\textbf{Params}\\\textbf{(M)}}
& \makecell{\textbf{Acc.}\\\textbf{(\%)}}
& \makecell{\textbf{Params}\\\textbf{(M)}}
& \makecell{\textbf{Acc.}\\\textbf{(\%)}}
& \makecell{\textbf{Params}\\\textbf{(M)}}
& \makecell{\textbf{Acc.}\\\textbf{(\%)}}
& \makecell{\textbf{Params}\\\textbf{(M)}}
& \textbf{(\%)} \\

\midrule

LinOSS (matched)
& $90.75_{\pm0.85}$ & 0.198
& $89.56_{\pm0.34}$ & 0.262
& $68.75_{\pm4.42}$ & 0.140
& $93.5_{\pm0.6}$ & 0.398
& 85.64 \\

\addlinespace[1pt]

P-SpikeSSM (matched)
& $75.68_{\pm2.27}$ & 0.205
& $89.69_{\pm0.63}$ & 0.265
& $70.00_{\pm1.71}$ & 0.142
& $96.4_{\pm0.4}$ & 0.500
& 82.94 \\

\addlinespace[1pt]

SH$^2$RFSSM (matched)
& $91.03_{\pm0.43}$ & 0.184
& $90.53_{\pm0.52}$ & 0.258
& $76.50_{\pm1.37}$ & 0.139
& $95.5_{\pm0.3}$ & 0.335
& 88.40 \\

\addlinespace[1pt]

mm-OscSpikeSSM
& $92.14_{\pm0.32}$ & 0.182
& $90.02_{\pm0.52}$ & 0.255
& $78.00_{\pm1.87}$ & 0.138
& $96.8_{\pm0.3}$ & 0.334
& 89.24 \\

\bottomrule
\end{tabularx}
\end{table}


\subsection{Radar based 3D Pose Estimation using Spiking SSM}

Having established the OscSpikeSSM core on generic sequences and smaller radar recognition tasks, we next develop application-specific architectures for more structured radar perception problems. For 3D pose estimation, we use RAPTR \citep{kato2025raptr} as a recent representative baseline that processes both horizontal and vertical radar heatmaps via Transformer-based cross-view fusion and a two-stage pose decoder. Our model addresses the same setting with OscSpikeSSM-based view-specific processing followed by depth-aware cross-view fusion, allowing us to examine whether oscillatory spiking state-space representations can replace attention-based multi-view modelling. We evaluate this formulation on the MMVR dataset, which represents each sample using paired horizontal-depth and vertical-depth mmWave radar heatmaps for 3D human pose estimation. The complementary views provide distinct spatial information while sharing a common depth axis.

\begin{figure*}[t]
    \centering
    \includegraphics[width=1.00\textwidth]{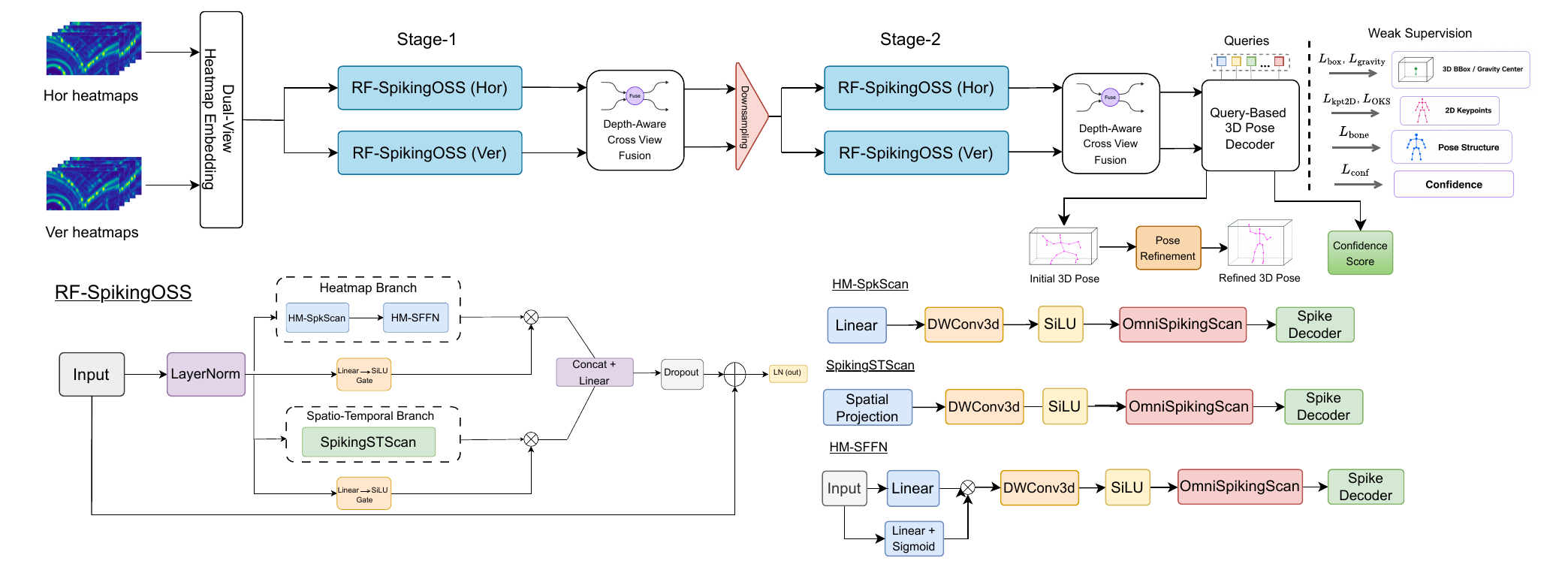}
    \caption{Overview of the proposed MMVR-OscSpikeSSM architecture for weakly supervised 3D human pose estimation. The principal architectural contributions include RF-SpikingOSS blocks with geometry-aware OscSpikeSSM scanning along temporal, spatial, and depth axes, depth-aware cross-view fusion, and structured query-based 3D pose prediction and refinement.}
    \label{fig:rf_spikingoss_architecture}
\end{figure*}

\textbf{MMVR-OscSpikeSSM Architecture (Figure~\ref{fig:rf_spikingoss_architecture}):} Given horizontal-depth and vertical-depth radar heatmaps, $\mathbf{X}_{\mathrm{hor}}\in\mathbb{R}^{B\times T\times W\times D}$ and
$\mathbf{X}_{\mathrm{ver}}\in\mathbb{R}^{B\times T\times H\times D}$,
the two views are independently embedded and processed by a two-stage encoder composed of RF-SpikingOSS blocks with depth-aware cross-view fusion. Each block combines a heatmap and a spatio-temporal branches built around the shared OscSpikeSSM core. To preserve the radar geometry, the state-space dynamics scan bidirectionally along the temporal, spatial, and depth axes, $\mathcal{D}=\{T^{+},T^{-},S^{+},S^{-},D^{+},D^{-}\}$, where $S$ denotes the horizontal or vertical spatial dimension. The two views are then combined through their shared depth axis, while the second encoder stage operates at reduced spatial and depth resolution before pose decoding. The fused representation is passed to a query-based decoder that generates and refines candidate 3D poses with confidence estimates. Training is weakly supervised, without fine-grained 3D keypoint annotations; matched queries are supervised using 3D geometric constraints, projected 2D keypoint and Object Keypoint Similarity (OKS) losses, bone-structure regularisation, and confidence supervision. We evaluate on the official MMVR P1S1 split using four synchronised horizontal-depth and vertical-depth radar frames per sample. Performance is reported using 3D box-center distance and horizontal, vertical, and depth edge errors in centimetres. Please refer to Appendix \ref{ssec:app:mmvr} for a detailed description of MMVR-OscSpikeSSM.

Tables~\ref{tab:mmvr_p1s1} and~\ref{tab:mmvr_efficiency} show that this MMVR-OscSpikeSSM substantially improves 3D pose estimation over RAPTR, reducing center-distance error by $3.41\times$ and the vertical and depth edge errors by $2.62\times$ and $2.82\times$, respectively, while maintaining comparable horizontal-edge error. It also improves center, vertical, and depth errors over MMVR-P-SpikeSSM, with a small tradeoff in the horizontal dimension. MMVR-P-SpikeSSM retains the probabilistic spiking SSM backbone of P-SpikeSSM, with certain modifications to the input and output interfaces adapted to MMVR, treating the dual-view heatmaps as a generic token sequence. In contrast, MMVR-OscSpikeSSM explicitly preserves the two radar views through axis-aware spiking scans, depth-aware cross-view fusion, and query-based pose refinement, which is consistent with the improved pose estimates. Compared with RAPTR, MMVR-OscSpikeSSM uses $6.37\times$ less model memory and $1.61\times$ lower theoretical compute energy, consistent with its more compact architecture and sparse spike-driven computation. This efficiency comes with a modest $1.29\times$ increase in wall clock time on the graphics processor. The ablation study further isolates the contribution of the recurrent core and scan configuration. Replacing OscSpikeSSM with a conventional LIF core increases the center and depth errors from $9.20$ and $17.92$, cm to $11.35$ and $18.64$, cm, respectively, providing the clearest evidence for the contribution of the proposed second-order oscillatory dynamics. The directional ablations show a more axis-dependent behaviour: forward-only scanning yields $8.48/22.41/4.00/17.11$, cm for center/$h$/$v$/$d$ error, while temporal-only scanning gives $8.43/20.87/4.64/17.11$, cm. These results indicate that the oscillatory core provides the clearest contribution, whereas bidirectional and multi-axis scanning produce a more balanced geometric representation across axes rather than uniformly minimising every individual error.  Table~\ref{tab:mmvr_p1s1} demonstrates the importance of the proposed radar-specific architecture, reducing the centre-distance error from 38.28 cm to 9.20 cm (4.16$\times$) while substantially improving all three edge-length errors. These gains highlight the architectural design as a principal contribution of RFspkSSM, extending the OscSpikeSSM core through  RF-SpikingOSS blocks, geometry-aware scanning, depth-aware cross-view fusion, and structured pose decoding.

\begin{table}[t]
    \centering
    \caption{Pose estimation performance (mean and standard deviation over three training runs) on MMVR. We use the P1S1 data split, which represents a single-person scenario in an open-space environment \citep{kato2025raptr, wan2024qrfpose, ho2024rtpose, yan2024personwifi3d}. Subscripts report the relative change with respect to RAPTR with $\downarrow$ denoting lower values.}
    \label{tab:mmvr_p1s1}

    \scriptsize
    \setlength{\tabcolsep}{6pt}
    \renewcommand{\arraystretch}{1.05}

    \setlength{\aboverulesep}{0.3pt}
    \setlength{\belowrulesep}{0.3pt}

    \begin{tabular}{c !{\vrule width 0.4pt} c c c c}
        \textbf{Method}
        & \textbf{Center distance (cm)}
        & \multicolumn{3}{c}{\textbf{Edge length error (cm)}} \\

        \cmidrule(lr){3-5}

        & & \textbf{(h)} & \textbf{(v)} & \textbf{(d)} \\

        \midrule

        Person-in-WiFi 3D
        & 136.14
        & 33.18
        & 95.43
        & 242.86 \\

        QRFPose
        & 210.75
        & 38.12
        & 73.69
        & 409.38 \\

        HRRadarPose
        & 164.46
        & 37.84
        & 74.00
        & 313.81 \\

        RAPTR
        & 31.41
        & 22.90
        & 10.66
        & 50.56 \\

        \midrule

        \rowcolor{gray!15}
        \textbf{MMVR-P-SpikeSSM}
        & 18.36 $\pm$ 0.24
        & 20.92 $\pm$ 0.03
        & 4.69  $\pm$ 0.07
        & 20.20 $\pm$ 0.26 \\

        \rowcolor{gray!15}
        Raw OscSpikeSSM
        & 38.28
        & 39.99
        & 65.14
        & 67.42 \\

        \rowcolor{gray!15}
        \textbf{MMVR-OscSpikeSSM}
        & 9.20 $\pm$ 0.59$_{\scriptscriptstyle\downarrow\,3.41\times}$
        & 22.26 $\pm$ 0.41$_{\scriptscriptstyle\downarrow\,1.03\times}$
        & 4.06  $\pm$ 0.17$_{\scriptscriptstyle\downarrow\,2.62\times}$
        & 17.92 $\pm$ 0.39$_{\scriptscriptstyle\downarrow\,2.82\times}$ \\

        \bottomrule
    \end{tabular}
    \vspace{1mm}
\end{table}

\begin{table}[t]
\centering
\caption{Computational efficiency on the MMVR P1S1 setting, using the metrics and inference protocols defined in Appendix~\ref{ssec:app:efficiency_metrics}. Subscripts show relative changes from RAPTR, with $\downarrow$/$\uparrow$ denoting lower/higher values.}
\label{tab:mmvr_efficiency}
\begin{tabular}{lccc}
\toprule
\textbf{Model} &
\textbf{Model Memory (MiB)} &
\textbf{Inference (ms/sample)} &
\textbf{Energy (mJ/sample)} \\
\midrule
RAPTR
& 27.87
& 154.86
& 35.90 \\

MMVR-OscSpikeSSM
& 4.37$_{\scriptscriptstyle\downarrow\,6.37\times}$
& 200.21$_{\scriptscriptstyle\uparrow\,1.29\times}$
& 22.29$_{\scriptscriptstyle\downarrow\,1.61\times}$ \\
\bottomrule
\end{tabular}
\end{table}

\begin{table}[t]

\centering
\caption{Comparison of raw and radar-specific OscSpikeSSM
architectures on MMVR P1S1.}
\label{tab:mmvr_arch_comparison}

\small
\setlength{\tabcolsep}{9pt}
\renewcommand{\arraystretch}{1.05}

\setlength{\aboverulesep}{0.3pt}
\setlength{\belowrulesep}{0.3pt}

\begin{tabular}{c !{\vrule width 0.4pt} c c c c}
\toprule
\textbf{Method}
& \textbf{Center distance (cm)}
& \multicolumn{3}{c}{\textbf{Edge length error (cm)}} \\

\cmidrule(lr){3-5}

& & \textbf{(h)} & \textbf{(v)} & \textbf{(d)} \\

\midrule

Raw OscSpikeSSM
& 38.28
& 39.99
& 65.14
& 67.42 \\

MMVR-OscSpikeSSM
& 9.20
& 22.26
& 4.06
& 17.92 \\

\bottomrule
\end{tabular}
\vspace{-2mm}
\end{table}


\subsection{Performance on Ego-Centric Hand Pose Estimation}
We next extend our spiking SSM backbone to dense radar-IMU hand-pose estimation \citep{lv2025egohand}, where accurate localisation requires preserving fine spatial evidence within each radar frame together with temporal consistency across consecutive observations. The model combines a dense radar encoder, spatially resolved spiking SSM processing, IMU-guided radar conditioning, query-based hand discovery and refinement, and a structured 21-joint prediction head. Rather than reducing each radar frame into a single vector, the model retains spatial radar tokens and applies a shared bidirectional spiking SSM along the temporal trajectory of each location. This preserves localised radar evidence while introducing temporal modelling at each spatial position. A wrist-prior branch adds coarse localisation cues, while the IMU stream is encoded separately and used to condition the radar features with motion information. Multi-hand prediction is handled with learnable hand queries that are refined over time and decoded using a structured hand model. The decoder predicts the wrist together with bone directions and lengths, followed by bounded joint residuals, rather than regressing all joint coordinates independently. Query assignments are maintained consistently across the sequence, allowing the model to preserve hand identity during temporal pose estimation. These components extend the spiking SSM model beyond a single temporal backbone by using the same state-space formulation for spatially resolved radar dynamics, IMU motion encoding, and hand-instance refinement.


We evaluate the mode on the EgoHands dataset, which provides synchronised mmWave radar and IMU measurements, as well as 3D hand keypoint annotations. Please refer to Appendix \ref{ssec:app:egohand} for a detailed explanation of architecture and evaluation protocols.
Table~\ref{tab:mmegohand_comparison} shows that EgoHands-OscSpikeSSM achieves the lowest MPJPE, improving over the strongest mmEgoHand (mmWave+IMU) baseline by $0.87$ mm and over the mmWave-only variant by $24.54$ mm. This improvement is consistent with the preservation of spatial radar tokens, IMU-guided conditioning, and structured query-based hand decoding. At the same time, EgoHands-OscSpikeSSM uses $21.53\times$ fewer parameters and model memory, and requires $1.53\times$ lower theoretical compute energy. The energy reduction is primarily enabled by the Spiking SSM backbone, which reduces dense MAC processing and shifts part of the sequence computation to sparse, spike-driven AC operations.


\begin{table*}[t]
\centering
\caption{
Comparison of EgoHands-OscSpikeSSM with existing methods on EgoHands \citep{lv2025egohand}. (a) MPJPE for 3D hand-pose estimation, averaged over two runs. (b) Computational efficiency is compared with mmEgoHand using the metrics and inference protocols defined in Appendix~\ref{ssec:app:efficiency_metrics}. Subscripts show relative changes from mmEgoHand, with $\downarrow$ denoting lower values.}
\label{tab:mmegohand_comparison}

\vspace{0.7em}

\scriptsize
\renewcommand{\arraystretch}{1.10}
\setlength{\tabcolsep}{8pt}
\setlength{\arrayrulewidth}{0.4pt}
\setlength{\aboverulesep}{0pt}
\setlength{\belowrulesep}{0pt}

\begin{tabularx}{\textwidth}{
>{\raggedright\arraybackslash}X
>{\centering\arraybackslash}p{1.35cm}
|
>{\raggedright\arraybackslash}p{2.05cm}
>{\centering\arraybackslash\hspace*{-3pt}}p{1.65cm}
>{\centering\arraybackslash\hspace*{-3pt}}p{2.55cm}
}

\toprule

\multicolumn{2}{c|}{\textbf{(a) 3D Hand Pose Estimation}}
&
\multicolumn{3}{c}{\textbf{(b) Model Efficiency}} \\

\midrule

\textbf{Method}
& \textbf{MPJPE$\downarrow$}
& \textbf{Metric}
& \textbf{mmEgoHand}
& \shortstack{\textbf{EgoHands-OscSpikeSSM}} \\

\midrule

mm4Arm~\citep{liu2022mm4arm} (mmWave+IMU)
& 165.19 mm
& \textbf{Parameters (M)}
& 293.11
& 13.61$_{\scriptscriptstyle\downarrow\,21.53\times}$ \\

mmEgoHand (w/o Context Decoder)
& 109.02 mm
& \textbf{Memory (MiB)}
& 1118.13
& 51.92$_{\scriptscriptstyle\downarrow\,21.53\times}$ \\

mmEgoHand (mmWave)
& 96.42 mm
& \textbf{Energy (mJ/clip)}
& 78.20
& 51.06$_{\scriptscriptstyle\downarrow\,1.53\times}$ \\

mmEgoHand (mmWave+IMU)
& 72.73 mm
& \textbf{Latency (ms/clip)}
& $40.95 \pm 0.19$
& $165.73 \pm 1.44$ \\

\midrule

\rowcolor{gray!15}
\textbf{EgoHands-OscSpikeSSM (Ours)}
& \textbf{71.86 mm}
& \multicolumn{3}{c}{} \\

\bottomrule

\end{tabularx}
\end{table*}


\subsection{Radar Signal Processing}
We next develop and evaluate RF-SpecSpkSSM, a radar signal-processing architecture that replaces conventional range and Doppler FFT stages with oscillatory spiking state-space dynamics. Using the Aircraft Marshalling dataset \citep{mueller2023aircraft}, whose raw FMCW measurements are publicly available, we study both the signal-processing front end and the complete recognition pipeline. The goal is to test whether these fixed spectral transforms can be replaced while preserving the range-Doppler structure required for downstream gesture classification. Conventional FMCW processing obtains range-Doppler representations through Fourier transforms along the fast- and slow-time dimensions. We replace these operations with the proposed RF-SpecSpkSSM spectral front end, retaining fixed Fourier-bin frequencies while learning the remaining front-end parameters from task labels. The remaining signal conditioning is kept close to the conventional radar pipeline to isolate the effect of the learned spectral processing. We then build an end-to-end spiking, state-space-based architecture that processes the learned range-Doppler sequence and models its temporal evolution for marshalling gesture classification. Please refer to Appendix \ref{ssec:app:radarsignalprocessing} for implementation details.

\begin{table}[!t]
    \centering
    \caption{Classification performance (mean $\pm$ standard deviation over five seeds) on the Aircraft Marshalling radar dataset \citep{vermunt2024fmcw}. Computational efficiency metrics and inference protocols are defined in Appendix~\ref{ssec:app:efficiency_metrics}. Subscripts show relative changes from EfficientNet-B1 \citep{vermunt2024fmcw}, with $\downarrow$/$\uparrow$ denoting lower/higher values.}
    \label{tab:aircraft_comparison}

    \scriptsize
    \setlength{\tabcolsep}{4pt}
    \renewcommand{\arraystretch}{1.08}

    \resizebox{\columnwidth}{!}{
    \begin{tabular}{l c c c c c}
        \toprule
        \textbf{Method}
        & \textbf{Params. (M)}
        & \textbf{Acc. (\%)}
        & \textbf{Memory (MiB)}
        & \textbf{Latency (ms)}
        & \textbf{Energy (mJ)} \\
        \midrule

        ResNet18
        & 11.2
        & 59.1
        & 42.6
        & 1.8
        & 8.5 \\

        EfficientNet-B1
        & 6.5
        & 64.6
        & 24.9
        & 3.8
        & 3.3 \\
        
        LeViT-128s
        & 7.0
        & 59.5
        & 26.8
        & 2.9
        & 0.4 \\

        LeViT-128
        & 8.4
        & 58.6
        & 32.2
        & 3.9
        & 2.0 \\

        MogaNet Tiny
        & 4.9
        & 66.9
        & 18.9
        & 7.5
        & 5.3 \\

        EfficientNet-B1 \citep{vermunt2024fmcw}
        & 6.5
        & 71.4
        & 24.7
        & 3.7
        & 3.3 \\

        \midrule

        \rowcolor{gray!15}
        \textbf{FFT-SpikingSSM (Ours)}
        & \textbf{0.6}
        & \textbf{64.5 $\pm$ 1.1}
        & \textbf{2.3}
        & \textbf{4.9}
        & \textbf{1.1} \\

        \rowcolor{gray!15}
        \textbf{RF-SpecSpkSSM (Ours)}
        & \textbf{0.6}$_{\scriptscriptstyle\downarrow\,10.8\times}$
        & \textbf{61.4 $\pm$ 2.1}
        & \textbf{2.4}$_{\scriptscriptstyle\downarrow\,10.3\times}$
        & \textbf{5.4}$_{\scriptscriptstyle\uparrow\,1.4\times}$
        & \textbf{0.9}$_{\scriptscriptstyle\downarrow\,3.6\times}$ \\

        \bottomrule 
    \end{tabular}}
\end{table}

From Table~\ref{tab:aircraft_comparison} we observe that RF-SpecSpkSSM achieves a compact radar-processing pipeline with only $0.6$M parameters and $2.4$ MiB of model memory. Compared with EfficientNet-B1 \citep{vermunt2024fmcw}, this corresponds to approximately $10.8\times$ lower parameter storage and $3.6\times$ lower theoretical compute energy, while incurring a modest $1.4\times$ increase in inference latency. Despite its substantially smaller model capacity, RF-SpecSpkSSM reaches $61.4\pm2.1\%$ accuracy, exceeding ResNet18 and both LeViT variants. FFT-SpikingSSM uses conventional FFT preprocessing, followed by the same OscSpikeSSM classifier, thereby providing a direct reference for evaluating the proposed front end. Replacing the fixed FFT stages with the spiking SSM front end of RF-SpecSpkSSM produces approximate range-Doppler representations with only a $3.1$ percentage-point accuracy tradeoff, while lowering the theoretical energy from $1.1$ to $0.9$ mJ per sample with nearly unchanged model size. This suggests that the oscillatory spiking front end can serve as a compact learned approximation to conventional FFT-based preprocessing, retaining competitive recognition performance. Moreover, this experiment extends the role of the proposed second-order oscillatory dynamics beyond temporal feature modelling: the same state-space principle is first used to form frequency-selective range-Doppler representations from raw radar measurements and subsequently to perform sequence modelling. This unifies learnable radar spectral processing and spiking state-space sequence modelling within a single architecture.

\section{Discussion}

We propose RFspkSSM, a family of radar-oriented spiking state-space models built around OscSpikeSSM, a second-order spiking SSM with stability-constrained underdamped dynamics, spike-dependent feedback, and subtractive reset. Across long-range time-series classification and heterogeneous radar sensing, the same oscillatory dynamics support point-cloud recognition, gesture classification, multi-view 3D pose estimation, and radar-IMU hand-pose estimation while preserving task-specific spatial and geometric structure. The models achieve strong performance with compact, energy-efficient capacity, including competitive long-sequence modelling, high mmWave recognition accuracy, and effective 3D human and hand-pose estimation in weakly supervised and multimodal settings. Efficiency results show favourable theoretical compute costs, while inference latency remains architecture and hardware-dependent. Beyond perception, RF-SpecSpkSSM replaces range and Doppler FFTs with compact spectral banks for raw FMCW processing, substantially reducing model size and theoretical energy while retaining competitive classification accuracy. Future work will focus on neuromorphic and edge hardware deployment on Intel Loihi 2 and Pulsar for real-time radar sensing.

\bibliographystyle{unsrtnat}
\bibliography{references}  






\appendix
\section{Appendix}

This appendix provides a detailed description of the proposed architectures, implementation settings, evaluation procedures, and additional experimental results. Section~\ref{ssec:app:ext_method} presents extended details of the OscSpikeSSM formulation, including its discretisation, neuronal dynamics, and parallel-scan implementation. The subsequent sections describe the task-specific architectures, training configurations, and additional results for long-range sequence classification and mmWave sensing, followed by detailed formulations and evaluation protocols for MMVR-based 3D pose estimation and EgoHands hand-pose estimation. Appendix further describes the Soli-OscSpikeSSM architecture and evaluation setup, including frame-level and early-recognition analyses. Finally, we provide architecture diagrams and additional implementation details for the radar signal-processing formulation.

\subsection{Extended Methods}
\label{ssec:app:ext_method}

\subsubsection{Neuronal Dynamics Comparison}

\begin{figure*}[!htbp]
    \centering

    \includegraphics[width=0.82\textwidth]{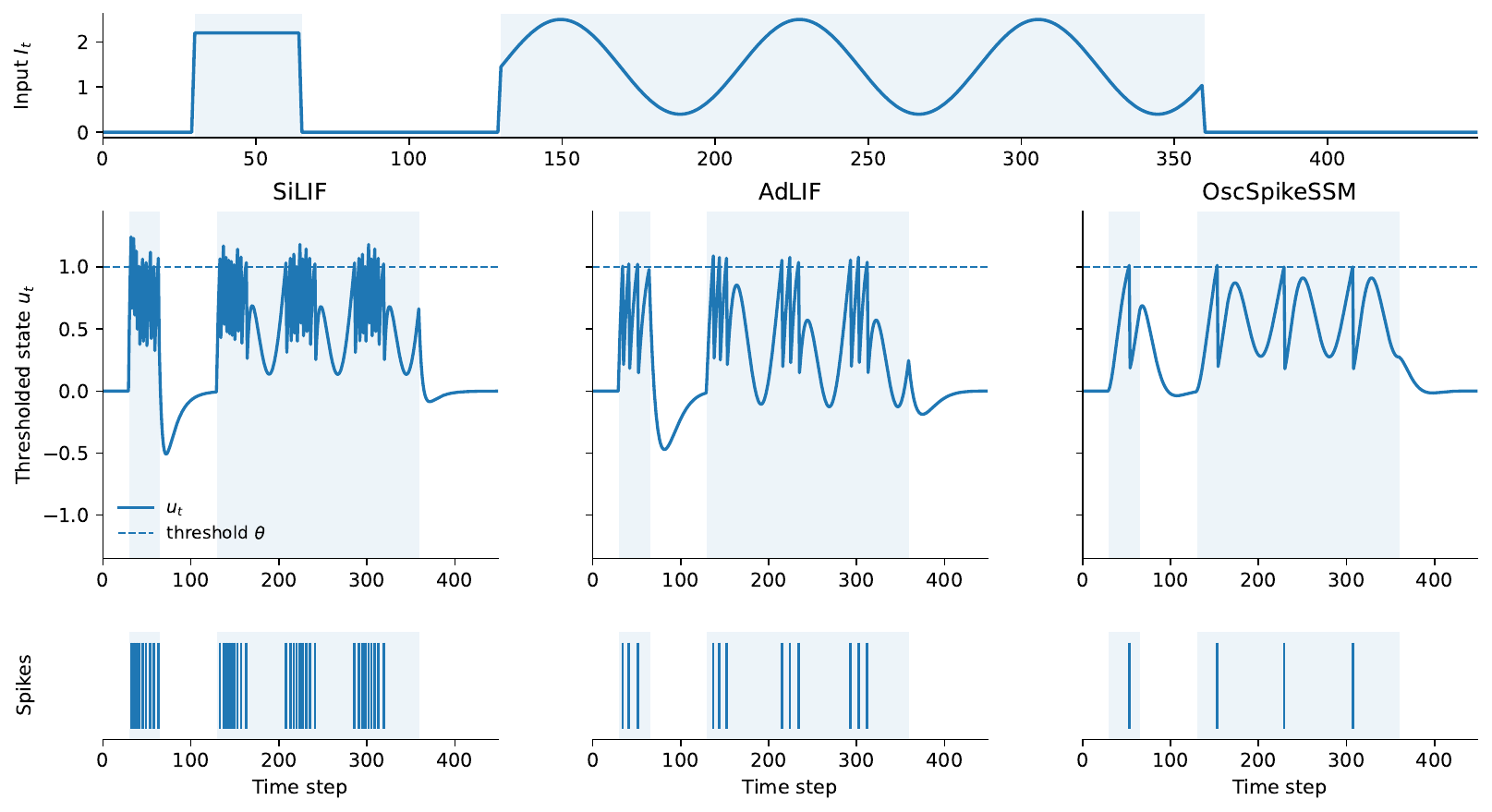}

    \caption{Comparison of SiLIF, AdLIF, and OscSpikeSSM. OscSpikeSSM exhibits sparser spike activity together with smooth second-order oscillatory latent-state evolution.}
    \label{fig:oscspikessm_neuron_dynamics}

    \vspace{-2mm}
\end{figure*}

Figure~\ref{fig:oscspikessm_neuron_dynamics} compares SiLIF, AdLIF, and OscSpikeSSM under the same input sequence and firing threshold. SiLIF exhibits dense reset-driven firing during sustained stimulation, whereas AdLIF reduces repeated firing through its adaptive dynamics \citep{Fabre2025SiLIFSS,yin2021adaptive}. In contrast, OscSpikeSSM maintains a bounded second-order oscillatory trajectory and produces substantially fewer, more temporally separated spikes under the same input and threshold. The distinction is particularly visible during the oscillatory input interval, where the state follows a regular oscillatory evolution while only isolated threshold crossings generate spikes. Following removal of the input, the state smoothly relaxes toward equilibrium without sustained firing, illustrating the stable underdamped dynamics imposed by the proposed parameterisation. Thus, rather than encoding temporal structure primarily through first-order membrane decay or adaptation, OscSpikeSSM retains it in the amplitude and phase evolution of its coupled oscillatory states while using sparse spikes as the inter-layer communication mechanism.




\subsubsection{Damped-IMEX Discretization}
\label{sssec:app:discrete}

Following IMEX discretisations of second-order oscillatory dynamics
\citep{rusch2025linoss}, we discretise the continuous state equations of the proposed model using a damped implicit-explicit update. At timestep $t$, the discrete states $u_t,v_t\in\mathbb{R}^{h}$, the projected input $I_t\in\mathbb{R}^{h}$, the spike vector $s_t\in\{0,1\}^{h}$, and the effective force $F_t\in\mathbb{R}^{h}$ are defined over the hidden dimension. The non-damping terms are collected into the effective force $F_t$, which is then used in the damped velocity update as
\begin{equation}
    F_t=-k\,u_{t-1}+B\,I_t-R\,s_{t-1}, \qquad
    v_t=\frac{v_{t-1}+\Delta t\,F_t}{1+\Delta t\,c}.
    \label{eq:imex_velocity_update}
\end{equation}
The damping term is treated implicitly through the denominator, while the restoring force, input drive, and spike-dependent feedback are evaluated from the previous state. A spike produces a subtractive reset of the position-like state, $\widetilde{u}_{t-1}=u_{t-1}-r_{\mathrm{reset}}s_{t-1}$, where $\widetilde{u}_{t-1}\in\mathbb{R}^{h}$, after which the state is evolved as $u_t=\widetilde{u}_{t-1}+\Delta t\,v_t$. The spike-dependent feedback and subtractive reset act on the dynamics in different ways: the former changes the oscillator's future trajectory by altering the velocity update through $R$, whereas the latter directly reduces the position-like state after a firing event.

\paragraph{Discrete-time stability.}
The parameterisation $c>0$ and $k>c^2/4$ guarantees stable underdamped continuous-time modes, but the learned step $\Delta t=\exp(\Delta t_{\log})$ is constrained only to be positive. For one hidden mode, let $\tau=\Delta t$ and $d=1+\tau c$.
With zero input and no spikes, the damped-IMEX update of Equation ~\ref{eq:imex_velocity_update} becomes $\mathbf z_t=A_d\mathbf z_{t-1}$, where

\begin{equation}
\mathbf z_t=[u_t,v_t]^\top,\quad
A_d=\frac{1}{d}
\begin{bmatrix}
d-\tau^2k & \tau\\
-\tau k & 1
\end{bmatrix}.
\label{eq:discrete_transition}
\end{equation}

Its eigenvalues are:
\vspace{-3mm}
\begin{equation}
\lambda_{\pm}=
\frac{2+\tau c-\tau^2k\pm
\sqrt{(2+\tau c-\tau^2k)^2-4(1+\tau c)}}{2(1+\tau c)}.
\label{eq:discrete_eigenvalues}
\end{equation}

Since $\det(A_d)=1/d$ and $\operatorname{tr}(A_d)=(d+1-\tau^2k)/d$, the three Jury conditions reduce to $\tau c/d>0$, $\tau^2k/d>0$, and
$(4+2\tau c-\tau^2k)/d>0$. Thus, for $c,k,\tau>0$, the unforced discrete transition is Schur stable if and only if \(\Delta t^2 k < 4 + 2\Delta t c\).

\paragraph{Spike feedback and reset.} With the input and spike terms retained, the implemented recurrence can be expressed as

\begin{equation}
\mathbf z_t = A_d\mathbf z_{t-1}
+\mathbf g I_t-\mathbf q s_{t-1},
\qquad
s_{t-1}=H(u_{t-1}-\theta).
\end{equation}

where
\vspace{-3mm}
\begin{equation}
\mathbf g=\frac{\tau B}{d}
\begin{bmatrix}\tau\\1\end{bmatrix},
\qquad
\mathbf q=
\begin{bmatrix}
    r_{\mathrm{reset}}+\tau^2R/d\\
    \tau R/d
\end{bmatrix}.
\end{equation}

The reset modifies the position state, whereas feedback modifies the velocity update and, through it, the position state. Although the threshold makes this recurrence nonlinear, the spike contribution is bounded since $s_t\in\{0,1\}$. For a mode with $\rho(A_d)<1$, there exist $M\geq1$ and $0<\eta<1$ satisfying $\|A_d^n\|\leq M\eta^n$. If $|I_t|\leq I_{\max}$, then
\vspace{-1mm}
\begin{equation}
\|\mathbf z_t\| \leq
M\eta^t\|\mathbf z_0\|
+\frac{M}{1-\eta}
\bigl(\|\mathbf g\|I_{\max}+\|\mathbf q\|\bigr).
\label{eq:spiking_boundedness}
\end{equation}

Hence, Schur stability of the homogeneous transition is sufficient for bounded state trajectories under bounded inputs, even with spike-dependent feedback and subtractive reset. This establishes bounded state trajectories under the stated conditions, rather than global asymptotic stability.

\paragraph{Stability of trained models.} Table~\ref{tab:discrete_stability_audit} reports the discrete-time stability analysis of the trained models. We report the minimum Jury margin $m_{\min}=\min_i(4+2\Delta t_i c_i-\Delta t_i^2k_i)$
and maximum spectral radius $\rho_{\max}(A_d)=\max_i \rho(A_{d,i})$. All evaluated modes satisfy the Schur stability condition,
with positive Jury margins and spectral radii below unity, confirming the stability of the homogeneous damped-IMEX transitions across the evaluated datasets.

\begin{table}[t]
\centering

\caption{
Discrete-time stability audit of the trained
RFspkSSM models. The minimum Jury margin
$m_{\min}$ and maximum spectral radius
$\rho_{\max}(A_d)$ are evaluated across the
learned oscillator modes in each model.
}
\label{tab:discrete_stability_audit}
\small
\setlength{\tabcolsep}{5pt}
\renewcommand{\arraystretch}{1.15}

\begin{tabular}{@{}lcc@{}}
\toprule

\textbf{Model}
& $\boldsymbol{m_{\min}}$
& $\boldsymbol{\rho_{\max}(A_d)}$ \\

\midrule

EigenWorms
& 4.1038 & 0.9748 \\

Google Soli
& 2.2909 & 0.9828 \\

MMVR
& 4.0448 & 0.9889 \\

Aircraft Marshalling
& 4.0899 & 0.9781 \\

\bottomrule
\end{tabular}
\end{table}

\paragraph{Adaptation of Learned Oscillatory Dynamics.}
To examine how OscSpikeSSM adapts its oscillatory dynamics during
training, we analyse the discrete-time eigenvalues before and after
optimisation on AOPHand and Google Soli, as shown in
Figure~\ref{fig:learned_oscillatory_modes}. For each oscillator,
we characterise its angular frequency and damping through
$\Omega_i = |\arg(\lambda_{+,i})|$ and
$\gamma_i = \log|\lambda_{+,i}|$, respectively, where
$\lambda_{+,i}$ denotes the discrete-time eigenvalue with
nonnegative imaginary part.

The initial oscillator modes are predominantly concentrated at
low angular frequencies. Following optimisation, AOPHand exhibits
a shift toward higher-frequency modes with increased damping,
while Google Soli shows a substantially broader distribution of
learned frequencies, extending to approximately
$2.7$ rad/frame. The optimised eigenvalues also occupy different
regions of the complex plane, reflecting changes in both
oscillation frequency and decay rate.

Importantly, the learned eigenvalues remain within the unit
circle, consistent with the discrete-time stability conditions
established above. These observations demonstrate that
OscSpikeSSM learns task-dependent oscillatory dynamics rather
than retaining its initial frequency and damping parameters.

\begin{figure}[t]
    \centering

    \includegraphics[width=0.49\linewidth]{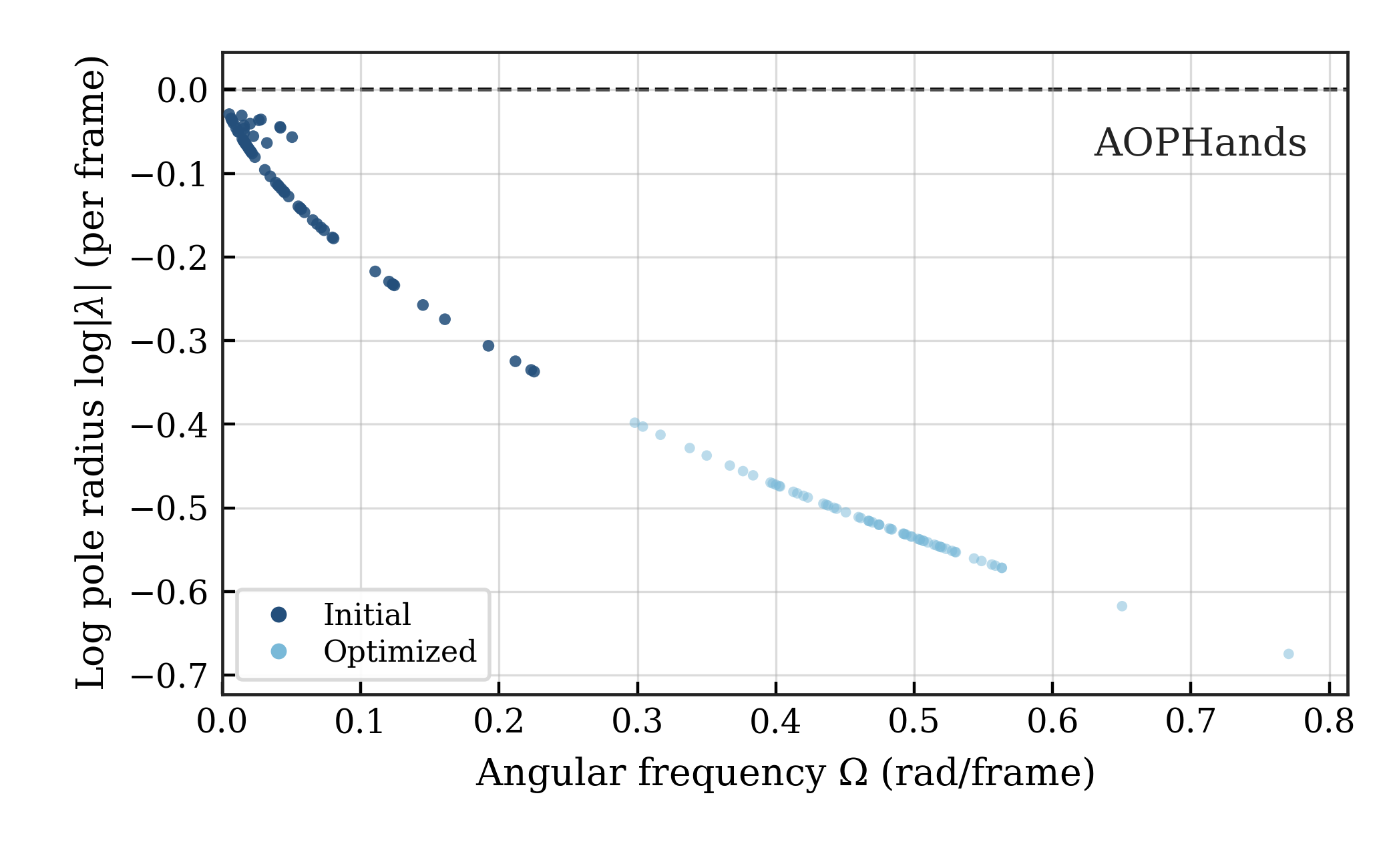}%
    \hfill
    \includegraphics[width=0.41\linewidth]{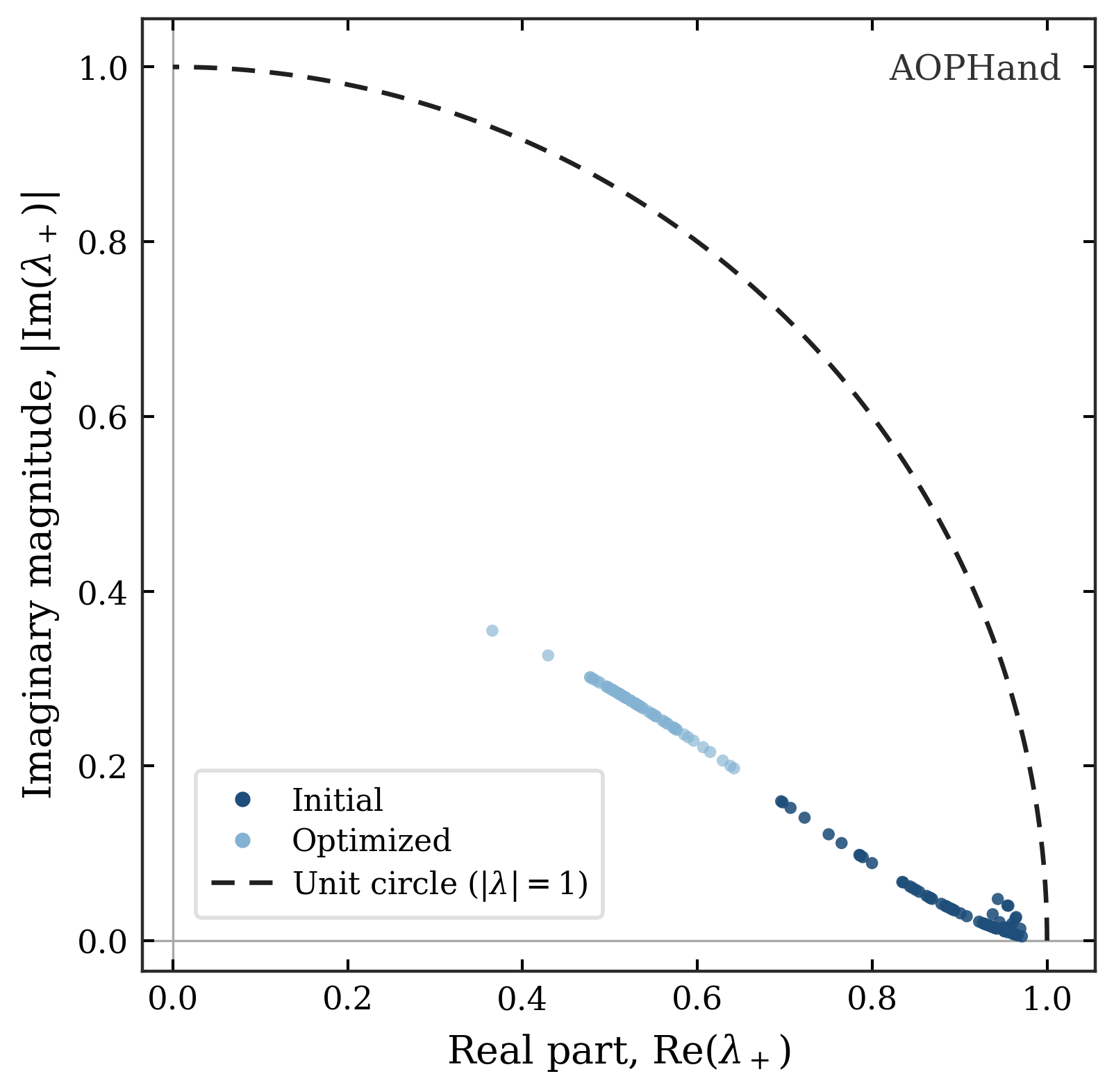}%

    \vspace{0.3cm}

    \includegraphics[width=0.49\linewidth]{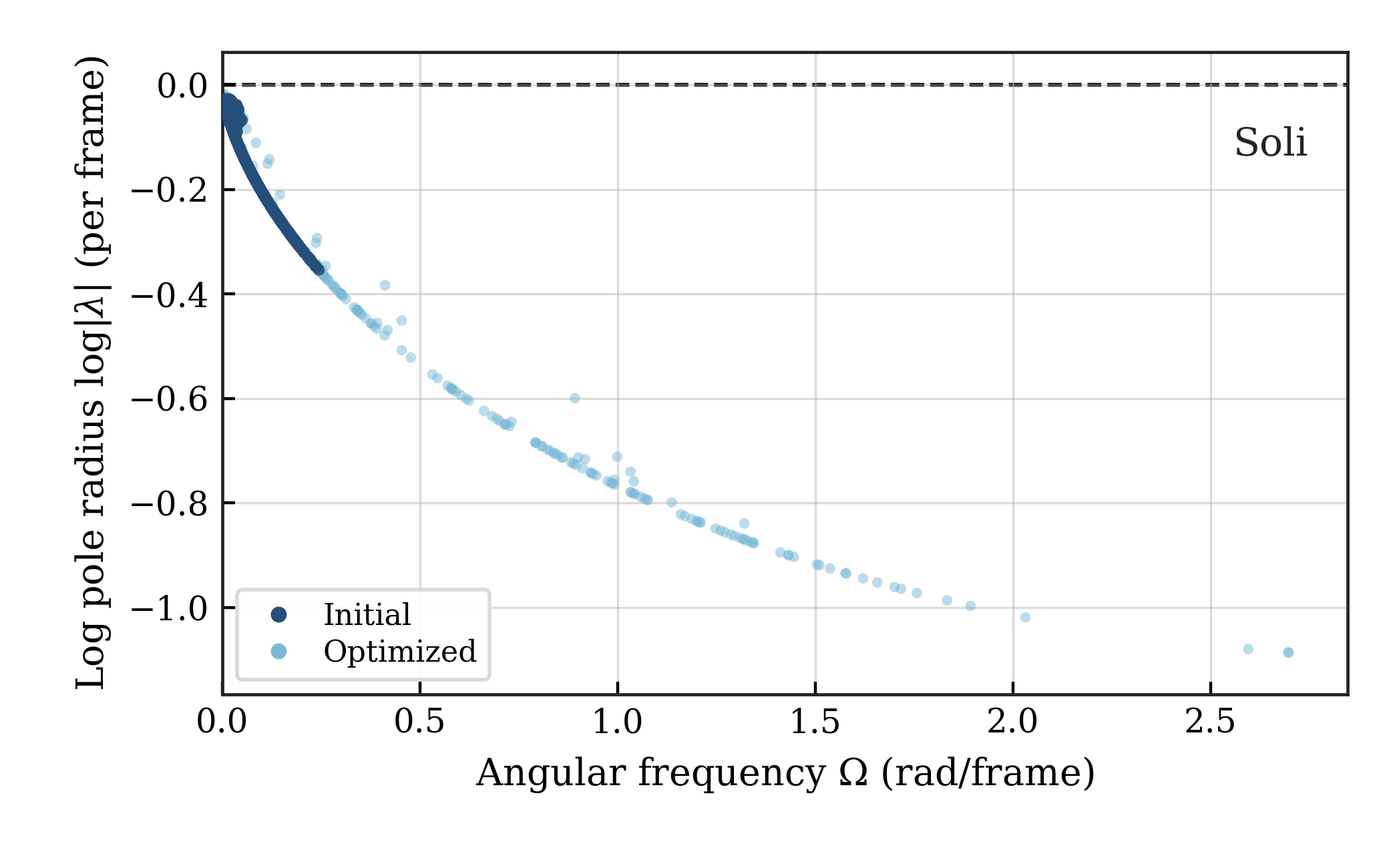}%
    \hfill
    \includegraphics[width=0.49\linewidth]{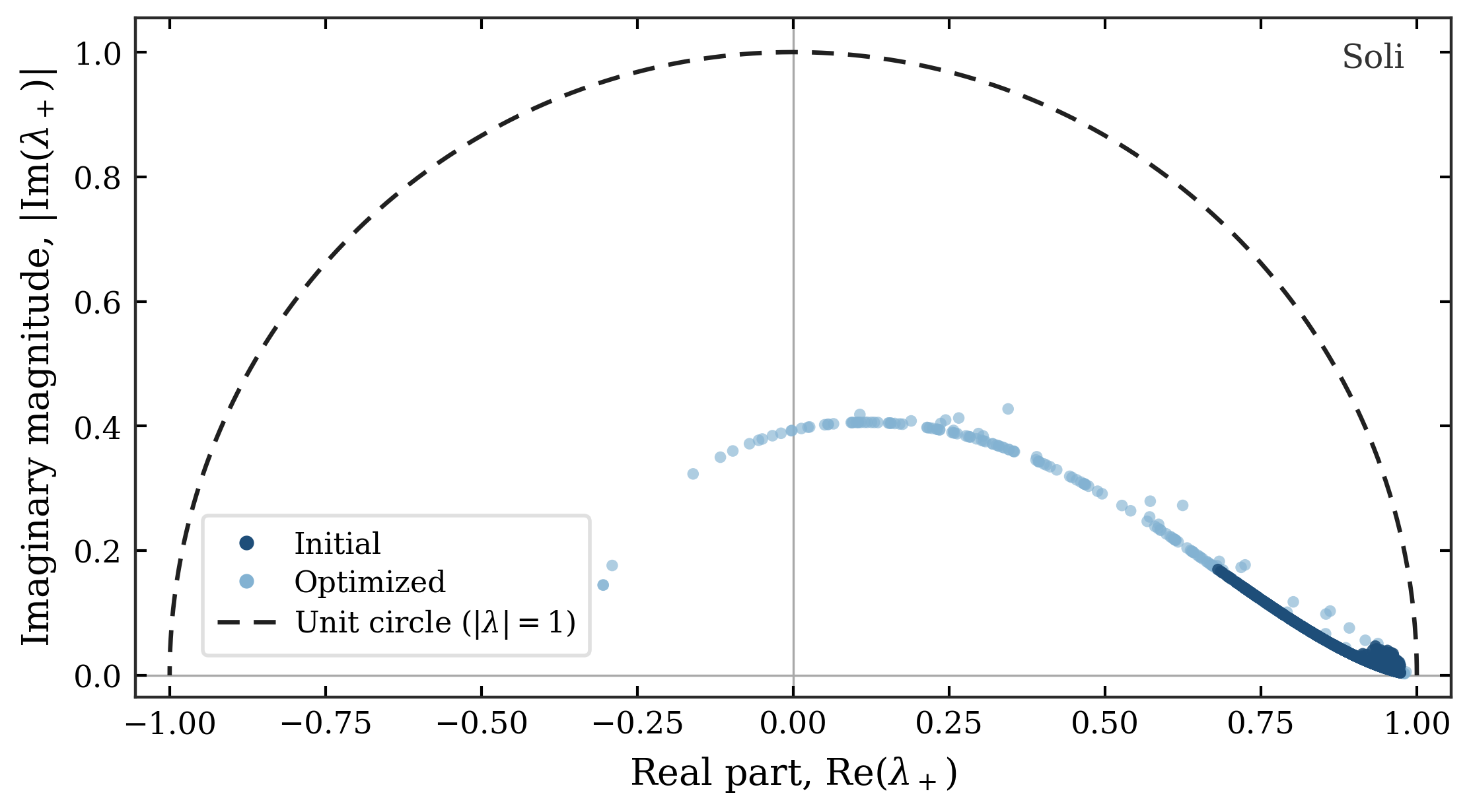}%

    \caption{ Initial and optimised discrete-time oscillator modes
    for AOPHand (top row) and Google Soli (bottom row).
    The left column shows angular frequency versus
    log pole radius, while the right column shows
    eigenvalue distributions in the complex plane.
    Dashed lines indicate stability boundaries.
    Training modifies the oscillation frequencies and
    damping characteristics, while all displayed poles
    remain within the unit circle.}

    \label{fig:learned_oscillatory_modes}
\end{figure}

\subsubsection{Approximate Parallel Scan}
\label{ssec:parallel_scan}

Because each OscSpikeSSM update depends on the previous state and spike, thresholding and reset make the recurrence nonlinear and prevent direct use of the associative scan employed by linear SSMs. Following Newton-based parallelisation of nonlinear recurrences \citep{danieli2026pararnn,gonzalez2024parallelrnn}, we formulate the full trajectory as a nonlinear system and linearise it at each Newton iteration. The resulting linearised affine recurrence is then evaluated across the sequence using an associative parallel prefix scan.

\paragraph{Nonlinear sequence formulation:}
For each hidden mode, we collect the two recurrent states as $\mathbf{z}_t=[u_t,v_t]^{\top}\in\mathbb{R}^{2}$. Since the hidden modes are independent under the element-wise OscSpikeSSM dynamics, the following derivation is applied in parallel over all $h$ hidden modes. The recurrence in Section~\ref{sec:oscspikessm} can therefore be written as
\begin{equation}
    \mathbf{z}_t=f_t(\mathbf{z}_{t-1},I_t),
    \qquad
    \mathbf{z}_0=\mathbf{0},
    \label{eq:parallel_nonlinear_recurrence}
\end{equation}
where $f_t(\cdot)$ includes the oscillatory state update together with spike-dependent feedback, thresholding, and subtractive reset.
Rather than evaluating Equation~\ref{eq:parallel_nonlinear_recurrence} sequentially, we solve for the complete trajectory $\mathbf{z}_{1:T}$ simultaneously. At Newton iteration $n$, the residual associated with timestep $t$ is
\begin{equation}
    \mathbf{r}_t^{(n)}
    =
    f_t(\mathbf{z}_{t-1}^{(n)},I_t)
    -
    \mathbf{z}_t^{(n)},
    \qquad
    \mathbf{r}_t^{(n)}\in\mathbb{R}^{2}.
    \label{eq:newton_residual}
\end{equation}
The sequential trajectory is recovered when these residuals vanish over the complete sequence. Owing to the first-order dependence on the preceding state,  the Jacobian of the stacked residual system is block lower-bidiagonal in time \citep{danieli2026pararnn,gonzalez2024parallelrnn}. We therefore avoid constructing the global Jacobian explicitly and operate instead on the local $2\times2$ transition Jacobians at each timestep.

\paragraph{Local Newton linearization.}
Let $\Delta\mathbf{z}_t^{(n)}$ denote the Newton correction at timestep $t$.
Linearising the transition around the current trajectory gives
\begin{equation}
    \mathbf{J}_t^{(n)}
    =
    \left.
    \frac{\partial f_t(\mathbf{z},I_t)}
         {\partial \mathbf{z}}
    \right|_{\mathbf{z}=\mathbf{z}_{t-1}^{(n)}}
    \in\mathbb{R}^{2\times2},
    \qquad
    \Delta\mathbf{z}_t^{(n)}
    =
    \mathbf{J}_t^{(n)}
    \Delta\mathbf{z}_{t-1}^{(n)}
    +
    \mathbf{r}_t^{(n)}.
    \label{eq:newton_linearization}
\end{equation}
Thus, each Newton step reduces the nonlinear recurrence to an affine recurrence over the two-dimensional state corrections.

For OscSpikeSSM, let $d=1+\Delta t\,c$ and let
$g_t$ denote the selected surrogate derivative of the spike function evaluated at
$u_{t-1}-\theta$. Suppressing the Newton-iteration superscript for clarity, the local transition Jacobian can be expressed as
\begin{equation}
    \mathbf{J}_t
    =
    \begin{bmatrix}
        J_{uu} & J_{uv} \\
        J_{vu} & J_{vv}
    \end{bmatrix}, 
    J_{vu}=-\frac{\Delta t\,(k+R\,g_t)}{d},
    \quad
    J_{vv}=\frac{1}{d},
    \quad
    J_{uu}=1-r_{\mathrm{reset}}g_t+\Delta t\,J_{vu},
    \quad
    J_{uv}=\frac{\Delta t}{d}.
    \label{eq:parallel_jacobian}
\end{equation}
The forward transition retains hard spike generation, while $g_t$ is used only in the local Jacobian for Newton linearisation. The Jacobian surrogate can therefore be changed without modifying the forward recurrence.

\paragraph{Associative block scan:}
The affine recurrence in Equation~\ref{eq:newton_linearization} can be written as $\Delta\mathbf{z}_t=\mathbf{A}_t\Delta\mathbf{z}_{t-1}+\mathbf{b}_t$, with
$\mathbf{A}_t=\mathbf{J}_t$ and $\mathbf{b}_t=\mathbf{r}_t$. Two consecutive affine transitions can be composed as
\begin{equation}
    (\mathbf{A}_2,\mathbf{b}_2)
    \boldsymbol{\cdot}
    (\mathbf{A}_1,\mathbf{b}_1)
    =
    \left(
        \mathbf{A}_2\mathbf{A}_1,\,
        \mathbf{A}_2\mathbf{b}_1+\mathbf{b}_2
    \right).
    \label{eq:affine_composition}
\end{equation}
This operator is associative, which allows the complete correction sequence to be obtained with a parallel prefix scan rather than a sequential forward scan. We use an inclusive Hillis-Steele scan \citep{hillis1986data}, where stage $j$ composes transitions separated by $2^j$ timesteps, for $j=0,\ldots,\lceil\log_2 T\rceil-1$. This reduces the temporal dependency depth from $T$ sequential updates to $\mathcal{O}(\log T)$ scan stages per Newton iteration. Since each hidden mode contributes only a $2\times2$ Jacobian block, the scan is vectorised across batch and hidden dimensions without forming a dense $2h\times2h$ Jacobian.

\paragraph{Parallel initialisation and Newton update:}
To initialise the complete trajectory without a sequential rollout, we follow the parallel initialisation strategy used in Newton-based recurrent solvers
\citep{danieli2026pararnn} and evaluate the transition at every timestep from a zero previous state,
\begin{equation}
    \mathbf{z}_t^{(0)}
    =
    f_t(\mathbf{0},I_t),
    \qquad
    t=1,\ldots,T.
    \label{eq:parallel_initialization}
\end{equation}
All initial states can therefore be computed simultaneously. The implementation also supports an all-zero initial trajectory. Once the parallel scan produces $\Delta\mathbf{z}_{1:T}^{(n)}$, the trajectory is updated as
\begin{equation}
    \mathbf{z}^{(n+1)}
    =
    \mathbf{z}^{(n)}
    +
    \omega\Delta\mathbf{z}^{(n)},
    \label{eq:newton_update}
\end{equation}
where $\omega$ controls the Newton step magnitude. During the iterations, we track the recurrence residual, the magnitude of the state correction, and the fraction of spikes that change between successive estimates. The solver can terminate after a prescribed number of iterations or once both the residual and the spike pattern have sufficiently stabilised.

After the final Newton iteration, spikes are obtained by applying the same hard threshold as in the sequential OscSpikeSSM to the estimated position-like states. Because only a finite number of Newton iterations is used and the non-differentiable spike threshold is locally approximated by a surrogate derivative, the recovered trajectory may differ from the exact sequential solution \citep{danieli2026pararnn,gonzalez2024parallelrnn,neftci2019surrogate}. During training, gradients are computed via reverse-mode automatic differentiation using unrolled Newton iterations and parallel prefix scans; neither implicit differentiation nor BPTT via the exact sequential recurrence is used. For the reported experiments, the Newton Jacobian uses a boxcar spike derivative, which is piecewise constant with respect to the state, so no second-order surrogate derivative is required. Gradients propagate through the residual evaluation, affine scan, Newton updates, and model parameters, while hard spike generation retains the standard first-order surrogate-gradient backward. We therefore refer to this execution path as an approximate parallel scan and use the sequential recurrence as the reference trajectory.

\begin{table}[t]
\caption{Inference comparison between sequential recurrence and approximate parallel scan on two UEA datasets - EthanolConcentration and MotorImagery. Inference latency is reported in milliseconds per batch, and speedup is computed relative to sequential execution for each dataset.}
\label{tab:parallel_scan_inference}
\centering
\small
\begin{tabular}{lccc@{\hspace{8pt}}ccc}
\toprule
& \multicolumn{3}{c}{\textbf{EthanolConcentration}}
& \multicolumn{3}{c}{\textbf{MotorImagery}} \\
\cmidrule(lr){2-4}
\cmidrule(lr){5-7}

\textbf{Execution}
& \textbf{Accuracy} 
& \textbf{Inference} 
& \textbf{Speedup}
& \textbf{Accuracy} 
& \textbf{Inference} 
& \textbf{Speedup} \\

& \textbf{(\%)} 
& \textbf{(ms/batch)} 
& \textbf{($\times$)}
& \textbf{(\%)} 
& \textbf{(ms/batch)} 
& \textbf{($\times$)} \\

\midrule

Sequential
& 29.8 $\pm$ 1.0
& 220.7
& 1.00
& 58.3 $\pm$ 0.9
& 370.8
& 1.00 \\

Approx. parallel ($K=2$)
& 28.8 $\pm$ 1.6
& 134.5
& $\uparrow$\, 1.6$\times$
& 58.2 $\pm$ 3.6
& 257.4
& $\uparrow$\, 1.4$\times$ \\

\bottomrule
\end{tabular}
\end{table}

For the approximate parallel scan, we use $K=2$ Newton iterations with damping factor $\omega=1.0$, initialising the trajectory by evaluating each timestep in parallel from a zero previous state. Accuracy is reported as mean $\pm$ standard deviation over five runs. Inference latency is measured using the same architecture, batch size, and hardware for both execution modes, with CUDA synchronisation and warm-up iterations before timing. As shown in Table~\ref{tab:parallel_scan_inference}, the approximate parallel scan reduces inference latency from 220.7 to 134.5\,ms/batch on Ethanol and from 370.8 to 257.4\,ms/batch on Motor, corresponding to $1.6\times$ and $1.4\times$ speedups, respectively, while maintaining comparable classification accuracy. These results indicate that reducing the sequential dependence of the recurrence provides a clear wall-clock advantage without substantially degrading task performance. This acceleration comes with a memory trade-off, as the parallel formulation requires higher peak memory to store the sequence-wide intermediate quantities and Jacobian terms used by the boxcar-based Newton scan.

\subsubsection{Role of Spike Reset}

The second-order dynamics of OscSpikeSSM are designed to retain temporal information through a persistent oscillatory state. After a threshold crossing, however, oscillatory spiking dynamics can lead to repeated firing when the state remains close to the firing boundary, a behaviour previously observed in resonate-and-fire neurons \citep{higuchi2024balanced}. We therefore apply the subtractive reset introduced in Sec.~\ref{sec:oscspikessm}, consistent with commonly used post-spike membrane-reset mechanisms in recurrent SNNs \citep{bellec2018long}, where $\tilde{u}_{t-1}-\theta=(u_{t-1}-\theta)-r_{\mathrm{reset}}$ for $s_{t-1}=1$. This operation directly increases the post-spike distance from the firing threshold, with $r_{\mathrm{reset}}$ controlling subsequent excitability: smaller values permit faster re-firing, whereas larger values require stronger state evolution to cross the threshold again.

Unlike a hard reset, the subtractive reset does not force the latent state to a fixed value. Residual information in the position-like state is preserved, while the velocity-like state $v_t$ is not directly reset, allowing the second-order trajectory to continue across spike events. This discourages redundant spike generation and promotes sparser activity, analogous to refractory regulation in biological spiking neurons \citep{higuchi2024balanced}. Since synaptic operation counts in SNNs scale with spike activity, reduced firing can lower the number of SOPs and the associated operation-based energy cost. The reset and spike-dependent feedback act on different components of the dynamics: the reset modifies the post-spike position state, whereas the feedback term alters the subsequent velocity update, thereby affecting the future oscillatory trajectory. Together, they regulate spiking while preserving the underlying oscillator dynamics.

\subsubsection{Theoretical Energy Estimation}
\label{sssec:app:energy_estimation}

We estimate theoretical compute energy using an operation-level proxy commonly adopted for ANN and SNN efficiency analysis \citep{horowitz2014computing}. For ANN models, computation is treated as dense multiply-accumulate (MAC) operations, giving
\begin{equation}
    E_{\mathrm{ANN}}
    =
    E_{\mathrm{MAC}}
    \sum_{\ell} \mathrm{FLOPs}_{\ell}.
\end{equation}
For SNN models, the real-valued input layer is computed densely using MACs, while subsequent spike-driven layers are modelled using accumulate (AC) operations. The synaptic operation count of layer $\ell$ is estimated as
\begin{equation}
    \mathrm{SOPs}_{\ell}
    =
    r_{\ell-1}\,\mathrm{FLOPs}_{\ell},
\end{equation}
where $r_{\ell-1}$ is the average presynaptic firing rate entering that layer. The corresponding SNN energy estimate is
\begin{equation}
    E_{\mathrm{SNN}}
    =
    E_{\mathrm{MAC}}\,\mathrm{FLOPs}_{1}
    +
    E_{\mathrm{AC}}
    \sum_{\ell=2}^{N_{\mathrm{lyr}}}
    \mathrm{SOPs}_{\ell}.
\end{equation}

Following the 45\,nm CMOS estimates of \citet{horowitz2014computing}, we use
$E_{\mathrm{MAC}}=4.6$\,pJ and $E_{\mathrm{AC}}=0.9$\,pJ per operation. Reported values are therefore analytical compute-energy estimates based on operation counts and measured firing activity, rather than direct hardware power measurements.

\subsection{Extended Results}
\label{ssec:results}

\begin{table}[t]

\centering

\caption{Radar input representations used across the RFspkSSM models. Input shapes
exclude the batch dimension.}
\label{tab:radar_input_preprocessing}

\scriptsize
\setlength{\tabcolsep}{3pt}
\renewcommand{\arraystretch}{1.18}

\begin{tabularx}{\linewidth}{
@{}
>{\raggedright\arraybackslash}p{0.22\linewidth}
>{\raggedright\arraybackslash}p{0.27\linewidth}
>{\raggedright\arraybackslash}X
@{}
}
\toprule

\textbf{Dataset}
& \textbf{Model Input}
& \textbf{Input Preparation} \\

\midrule

AOPHand
& Point cloud, $4\times256$
& Subsampling/padding to 64 points,
training-set normalisation, and
$16\times16$ reshaping. \\

mmFiT
& Point cloud, $4\times256$
& Subsampling/padding to 64 points,
training-set normalisation, and
$4\times8\times8$ reshaping. \\

MMActivity
& Point cloud, $4\times256$
& Subsampling/padding to 64 points,
native feature scale, and
$16\times16$ reshaping. \\

Google Soli
& Range-Doppler,
$40\times1024$
& Single-channel selection and
frame-wise flattening. \\
\addlinespace[3pt]
MMVR
& Dual-view heatmaps,
$4\times256\times128$
per view
& Precomputed, temporally synchronised horizontal-depth and vertical-depth heatmaps. \\
\addlinespace[3pt]
EgoHands
& Radar--IMU sequences,
$T=30$
& Temporally synchronised radar and IMU sequences. \\
\addlinespace[3pt]
Aircraft
Marshalling
& Raw FMCW ADC,
$960\times512$
& Fast- and slow-time DC removal, Hann windowing, and segmentation into 17 overlapping windows (192 chirps, hop 48). \\

\bottomrule
\end{tabularx}
\end{table}

\subsubsection{Computational efficiency metrics}
Unless stated otherwise, model memory denotes the static FP32 storage required by the learnable model parameters. Theoretical compute energy is estimated from the numbers of multiply-accumulate (MAC) and accumulate (AC) operations using the operation-level energy model (Appendix~\ref{sssec:app:energy_estimation}) across all compared methods; these values therefore represent analytical compute-energy estimates. Wall-clock inference is measured on an NVIDIA RTX 4500 Ada Generation GPU at batch size~1. Table~\ref{tab:mmwave_efficiency} reports full-test-set inference time averaged over three runs; Table~\ref{tab:soli_efficiency} reports per-sample latency over 100 timed iterations; Table~\ref{tab:mmvr_efficiency} reports per-sample latency over 1000 timed iterations; Table~\ref{tab:mmegohand_comparison} reports per-clip latency as the mean and standard deviation over three runs of 100 timed iterations; and Table~\ref{tab:aircraft_comparison} reports per-sample batch-1 inference latency.
\label{ssec:app:efficiency_metrics}

\subsubsection{Long Range Classification}
\label{ssec:app:longclassify}

 We consider the three long sequence datasets - EigenWorms, EthanolConcentration, and MotorImagery from the UEA multivariate time-series archive, spanning sequence lengths from moderately long trajectories to the $17{,}984$-step EigenWorms benchmark. This experiment tests the long-range sequence modelling capability of the proposed second-order spiking dynamics (OscSpikeSSM) before evaluating the same core formulation on the more specialised radar-based tasks that follow. Although recent resonate-and-fire (R\&F) neuron-based SSMs have achieved strong performance on long-range classification benchmarks \citep{agrawal2026a}, their hardware realisation can require larger circuit footprints and silicon area than simpler LIF-family neurons \citep{le2023resonate}. This can reduce the achievable neuron density on area-constrained hardware, limiting the number of neurons that can be implemented within a given chip area. This hardware gap motivates the development of oscillatory spiking dynamics that retain the simplicity of LIF-family neuron implementations while improving their ability to model long temporal dependencies. Table~\ref{tab:long_range_classify} provides a comprehensive comparison of OscSpkSSM with transformer, first-order SSM, second-order SSM, and spiking baselines across the three long-range classification datasets.

 \begin{table}[!t]
\centering
\caption{Classification accuracy (\%) on selected long-range UEA
multivariate time-series benchmarks. Results are reported as the mean
$\pm$ standard deviation across five training runs with different seeds. Sequence length and number of classes are
shown below each dataset name. \textsuperscript{$\dagger$}OscSpkSSM does not employ auxiliary nonlinear activation functions such as GELU or GLU.}
\label{tab:long_range_classify}

\vspace{1mm}
\small
\setlength{\tabcolsep}{5.0pt}
\renewcommand{\arraystretch}{1.02}
\setlength{\aboverulesep}{0.4pt}
\setlength{\belowrulesep}{0.4pt}

\begin{tabular}{@{}l c c c c | c@{}}
\toprule
\textbf{Seq/Class}
&
& 17,984/5
& 1,751/4
& 3,000/2
& \\

& \textbf{LIF-SNN}
& \textbf{Worms}
& \textbf{Ethanol}
& \textbf{Motor}
& \textbf{Avg} \\
\midrule

\multicolumn{6}{c}{\textit{Transformer Methods}} \\
\midrule
Transformer (2017)
& No  & OOM
& $40.5 \pm 6.3$
& $50.5 \pm 3.0$
& 45.5 \\

RFormer (2024)
& No
& $90.3 \pm 0.1$
& $34.7 \pm 4.1$
& $55.8 \pm 6.6$
& 60.3 \\

\midrule
\multicolumn{6}{c}{\textit{First-Order Methods}} \\
\midrule
NCDE (2020)
& No
& $75.0 \pm 3.9$
& $29.9 \pm 6.5$
& $49.5 \pm 2.8$
& 51.5 \\

NRDE (2021)
& No
& $83.9 \pm 7.3$
& $25.3 \pm 1.8$
& $47.0 \pm 5.7$
& 52.1 \\

Log-NCDE (2024)
& No
& $85.6 \pm 5.1$
& $34.4 \pm 6.4$
& $53.7 \pm 5.3$
& 57.9 \\

S5 (2023)
& No
& $81.1 \pm 3.7$
& $24.1 \pm 4.3$
& $47.7 \pm 5.5$
& 51.0 \\

LRU (2023)
& No
& $87.8 \pm 2.8$
& $21.5 \pm 2.1$
& $48.4 \pm 5.0$
& 52.6 \\

S6 (2024)
& No
& $85.0 \pm 16.1$
& $26.4 \pm 6.4$
& $51.3 \pm 4.7$
& 54.2 \\

Mamba (2024)
& No
& $70.9 \pm 15.8$
& $27.9 \pm 4.5$
& $47.7 \pm 4.5$
& 48.8 \\

AUSSM* (2025)
& No
& $82.6 \pm 3.4$
& $4.7 \pm 4.1$
& $2.6 \pm 5.5$
& 30.0 \\

PD-SSM (2025)
& No
& $90.0 \pm 5.7$
& $34.7 \pm 4.0$
& $60.0 \pm 3.7$
& 61.6 \\

\midrule
\multicolumn{6}{c}{\textit{Second-Order SSM Methods}} \\
\midrule
BioOSS* (2025)
& No
& $92.8 \pm 5.2$
& $33.4 \pm 10.7$
& $55.8 \pm 5.8$
& 60.7 \\

LinOSS (2025)
& No
& $95.0 \pm 4.4$
& $29.9 \pm 0.6$
& $60.0 \pm 7.5$
& 61.6 \\

Lin-HSSM-BPTT (2025)
& No
& $78.3 \pm 7.5$
& $29.9 \pm 0.6$
& $48.1 \pm 5.7$
& 52.1 \\

Lin-HSSM-RHEL (2025)
& No
& $75.0 \pm 9.9$
& $29.9 \pm 0.6$
& $51.6 \pm 5.0$
& 52.2 \\

Nonlin-HSSM-BPTT (2025)
& No
& $51.1 \pm 7.2$
& $29.9 \pm 0.6$
& $56.5 \pm 7.6$
& 45.8 \\

Nonlin-HSSM-RHEL (2025)
& No
& $50.6 \pm 6.7$
& $29.9 \pm 0.6$
& $53.0 \pm 5.7$
& 44.5 \\


\midrule
\multicolumn{6}{c}{\textit{Spiking Methods}} \\
\midrule

SiLIF/AdLIF (2025)
& Yes
& $78.5 \pm 6.1$
& $29.6 \pm 1.1$
& $55.6 \pm 2.9$
& 54.6 \\

P-SpikeSSM (2025)
& Yes
& $85.5 \pm 7.2$
& $32.2 \pm 6.1$
& $51.3 \pm 7.5$
& 56.3 \\

SpikingSSM (2025)
& Yes
& $85.6 \pm 2.3$
& $21.6 \pm 7.4$
& $55.6 \pm 12.4$
& 54.3 \\

\midrule
\textbf{OscSpkSSM (Ours)}\textsuperscript{$\dagger$}
& \textbf{Yes}
& \textbf{85.4 $\pm$ 1.9}
& \textbf{29.8 $\pm$ 1.0}
& \textbf{58.3 $\pm$ 0.9}
& \textbf{57.8} \\

\bottomrule
\end{tabular}
\end{table}

\subsubsection{mmWave Sensing with OscSpikeSSM}

\label{ssec:app:mmwave}

Each radar frame retains up to $64$ points represented by $(x,y,z,v)$ and is spatially encoded before temporal modelling. The following sections provide the dataset-specific spatial representations, training configurations, and evaluation settings for AOPHand, mmFiT, and MMActivity.

\subsubsubsection{Architecture}

\textbf{Point-Cloud Sequence Representation:} Given the point-cloud representation introduced in the main text, longer or denser radar frames are uniformly sub-sampled, while shorter inputs are zero-padded. This yields $\mathbf{X}\in\mathbb{R}^{B\times T\times P\times4}$, which is flattened over the point and feature dimensions to $\mathbf{X}\in\mathbb{R}^{B\times4\times256}$. AOPHand and mmFiT are normalised using training-set channel statistics, whereas MMActivity retains its native feature scale.

\textbf{Frame-Level Spatial Encoding:} In mm-OscSpikeSSM, each of the four radar frames is independently processed by a shared convolutional encoder, with weights reused across time to extract compact spatial features while preserving frame order. The encoder uses three convolutional layers, global spatial pooling, and a linear projection, producing $\mathbf{F}\in\mathbb{R}^{B\times T\times D}$. The resulting sequence is then passed to the OscSpikeSSM backbone, while the spatial arrangement is adapted to each dataset.

\textbf{AOPHand:} For AOPHand, the $256$-dimensional frame vector is reshaped to a single-channel $16\times16$ map. The spatial encoder uses convolutional widths of $64$ and $96$ with SiLU activations and projects each frame to a $256$-dimensional embedding. The resulting four-frame sequence is processed by one bidirectional OscSpikeSSM layer with $64$ hidden units per temporal direction. The forward and backward representations are concatenated before deterministic temporal averaging and classification into the six gesture classes.

\textbf{mmFiT:} For mmFiT, the point structure is retained more explicitly by interpreting the four point attributes $(x,y,z,v)$ as channels and arranging the $64$ points on an $8\times8$ grid. The resulting $4\times8\times8$ frame representation is processed by the spatial encoder with channel widths $64$ and $128$ and SiLU activations, producing a $128$-dimensional frame embedding. Temporal modelling remains causal and is performed by two stacked unidirectional OscSpikeSSM layers with $64$ hidden units each. The two layers are followed by mean temporal pooling and classification into the seven fitness activities.

\textbf{MMActivity:} MMActivity uses the single-channel $16\times16$ frame representation, as in AOPHand, but employs a smaller spatial and temporal model to account for the limited dataset size. The spatial encoder uses convolutional widths of $48$ and $96$ with GELU activations and projects each frame to a $96$-dimensional embedding. A single bidirectional OscSpikeSSM layer with $32$ hidden units per direction then models the four-frame sequence. The forward and reverse temporal features are concatenated and averaged across time before the final linear classifier predicts one of the five activity classes.

\textbf{Spiking State-Space Processing and Readout:} Let $\mathbf{F}=[\mathbf{f}_1,\ldots,\mathbf{f}_T]\in\mathbb{R}^{B\times T\times D}$ denote the sequence of frame-level embeddings produced by the spatial encoder. At each time step, $\mathbf{f}_t$ drives the OscSpikeSSM dynamics, which update the continuous-valued oscillatory states and generate a thresholded spike representation for temporal propagation. After the final OscSpikeSSM layer, the sequence representation is averaged over the $T$ frames and passed directly to a linear classification head. No additional recurrent or attention-based temporal module is applied after the OscSpikeSSM backbone.

Taken together, these task-specific configurations retain a common mm-OscSpikeSSM design while adapting the spatial representation and temporal organisation to each dataset. Relative to the reference SpikingLeNet pipeline \citep{liao2026frequency}, the temporal component replaces first-order membrane-based integration with second-order oscillatory state-space dynamics over the radar embedding sequence. The same OscSpikeSSM core therefore supports both bidirectional context aggregation and causal temporal modelling while preserving sparse spike-based communication.

\subsubsubsection{Evaluation Settings}
\label{sssec:app:evaluation_settings}

\textbf{Evaluation Protocol:}
We follow the $80/20$ train-test partition produced by the point-cloud preprocessing pipeline for all three datasets \citep{liao2026frequency}. AOPHand contains $2017/504$ train/test samples across six classes, mmFiT $2475/619$ samples across seven classes, and MMActivity $160/40$ samples across five classes. We followed the standard evaluation protocol adopted in the reference model \citep{liao2026frequency}.

\textbf{Training Configuration:}
All models are optimised using AdamW with dataset-specific configurations. AOPHand is trained for $200$ epochs with batch size $64$, learning rate $1.45\times10^{-3}$, weight decay $1.72\times10^{-3}$, threshold $0.60$, reset magnitude $1.0$, gradient clipping at $2.0$, and spike-activity regularisation weight $1.39\times10^{-3}$.

mmFiT is trained for $150$ epochs with batch size $16$, learning rate $1.55\times10^{-3}$, weight decay $9.84\times10^{-5}$, threshold $0.55$, reset magnitude $0.75$, gradient clipping at $1.0$, and spike-activity regularisation weight $2.49\times10^{-3}$.

MMActivity is trained for $150$ epochs with batch size $8$, learning rate $2.00\times10^{-3}$, weight decay $1.89\times10^{-5}$, threshold $0.25$, reset magnitude $1.0$, and gradient clipping at $1.0$. Owing to its smaller training set, we use label smoothing of $0.05$, disable class weighting, and apply a firing-rate regulariser that encourages activity within $[0.02,0.10]$.

\begin{table*}[t]
\centering
\caption{Classification accuracy and parameter count on AOPHand, mmFiT,
and MMActivity datasets. Reference results are reported as mean $\pm$ standard
deviation over three runs, while our results are reported over five runs with different seeds. Text in bold and underlined denotes the first- and second-best accuracies and the smallest and second-smallest SNN models. }
\label{tab:mmwave_sensing_results}
\vspace{2.2mm}

\small
\setlength{\tabcolsep}{3pt}
\renewcommand{\arraystretch}{1.10}

\setlength{\aboverulesep}{0pt}
\setlength{\belowrulesep}{0pt}

\makebox[\textwidth][l]{%
\begin{tabularx}{1.03\textwidth}{
@{}
>{\raggedright\arraybackslash}p{0.18\textwidth}
*{6}{>{\centering\arraybackslash}X}
!{\vrule width 0.4pt}
>{\centering\arraybackslash}X
@{}
}
\toprule
& \multicolumn{2}{c}{\textbf{AOPHand}}
& \multicolumn{2}{c}{\textbf{mmFiT}}
& \multicolumn{2}{c}{\textbf{MMActivity}}
& \multicolumn{1}{c}{} \\

\cmidrule(lr){2-3}
\cmidrule(lr){4-5}
\cmidrule(l){6-7}

\textbf{Baseline}
& \textbf{Accuracy (\%)}
& \textbf{Params (M)}
& \textbf{Accuracy (\%)}
& \textbf{Params (M)}
& \textbf{Accuracy (\%)}
& \multicolumn{1}{c}{\textbf{Params (M)}}
& \multicolumn{1}{c}{\textbf{Avg}} \\
\midrule

MLP
& $69.70_{\pm0.99}$ & 4.327
& $66.51_{\pm2.02}$ & 4.327
& $60.83_{\pm2.89}$ & 4.327
& 65.68 \\

LeNet
& $60.86_{\pm1.68}$ & 4.191
& $62.36_{\pm0.58}$ & 4.192
& $59.17_{\pm3.82}$ & 4.191
& 60.80 \\

VGG9
& $74.39_{\pm0.61}$ & 31.603
& $69.36_{\pm2.15}$ & 31.605
& $70.00_{\pm4.33}$ & 31.601
& 71.25 \\

VGG16
& $67.92_{\pm6.02}$ & 70.313
& $65.43_{\pm0.58}$ & 70.315
& $62.50_{\pm4.33}$ & 70.311
& 65.28 \\

ResNet18
& $72.47_{\pm1.30}$ & 11.173
& $71.94_{\pm1.29}$ & 11.174
& $61.67_{\pm6.29}$ & 11.173
& 68.69 \\

ResNet50
& $72.54_{\pm0.80}$ & 23.514
& $71.84_{\pm1.97}$ & 23.516
& $61.67_{\pm2.89}$ & 23.512
& 68.68 \\

ResNet101
& $69.70_{\pm0.72}$ & 42.506
& $72.64_{\pm0.25}$ & 42.508
& $64.17_{\pm1.44}$ & 42.504
& 68.84 \\

RNN
& $26.40_{\pm9.25}$ & 0.026
& $22.56_{\pm5.93}$ & 0.026
& $48.33_{\pm1.44}$ & 0.025
& 32.43 \\

GRU
& $67.52_{\pm5.73}$ & 0.075
& $14.11_{\pm0.38}$ & 0.075
& $47.50_{\pm2.50}$ & 0.075
& 43.04 \\

LSTM
& $20.71_{\pm1.12}$ & 0.100
& $13.14_{\pm0.52}$ & 0.100
& $54.17_{\pm7.64}$ & 0.100
& 29.34 \\

BiLSTM
& $46.14_{\pm1.40}$ & 0.200
& $12.98_{\pm0.89}$ & 0.200
& $45.83_{\pm3.82}$ & 0.200
& 34.98 \\

CNN-GRU
& $61.98_{\pm9.44}$ & 0.463
& $67.80_{\pm0.49}$ & 0.463
& $65.00_{\pm2.50}$ & 0.463
& 64.93 \\

ViT
& $21.39_{\pm3.31}$ & 2.176
& $36.40_{\pm5.65}$ & 2.176
& $65.83_{\pm5.77}$ & 2.175
& 41.21 \\

\midrule

SpikingLeNet
& $83.70_{\pm4.24}$ & 4.191
& $73.67_{\pm1.55}$ & 4.192
& $75.00_{\pm6.61}$ & 4.191
& 77.46 \\

SpikingVGG9
& $88.51_{\pm0.40}$ & 31.603
& $75.93_{\pm1.82}$ & 31.605
& $\underline{75.83_{\pm6.29}}$ & 31.601
& 80.09 \\

SpikingVGG16
& $86.86_{\pm0.60}$ & 70.313
& $70.65_{\pm2.51}$ & 70.315
& $65.83_{\pm2.89}$ & 70.311
& 74.45 \\

SEW-ResNet18
& $88.97_{\pm0.64}$ & 11.173
& $78.57_{\pm1.21}$ & 11.174
& $66.67_{\pm3.82}$ & 11.173
& 78.07 \\

SEW-ResNet50
& $86.01_{\pm1.02}$ & 23.514
& $76.20_{\pm1.17}$ & 23.516
& $65.83_{\pm1.44}$ & 23.512
& 76.01 \\

MS-ResNet18
& $90.96_{\pm0.31}$ & 11.178
& $85.08_{\pm0.73}$ & 11.178
& $65.83_{\pm3.82}$ & 11.177
& 80.62 \\

MS-ResNet50
& $89.51_{\pm0.69}$ & 23.514
& $85.41_{\pm0.83}$ & 23.516
& $67.50_{\pm4.33}$ & 23.512
& 80.81 \\

SpikFormer
& $91.29_{\pm1.58}$ & 2.566
& $83.58_{\pm0.52}$ & 2.567
& $\underline{75.83_{\pm1.44}}$ & 2.566
& \underline{83.57} \\

SDT
& $88.31_{\pm0.52}$ & 6.081
& $82.87_{\pm1.32}$ & 6.081
& $69.17_{\pm3.82}$ & 6.080
& 80.12 \\

QKFormer
& $90.17_{\pm0.58}$ & \underline{2.414}
& $83.36_{\pm0.70}$ & \underline{2.414}
& $66.67_{\pm2.89}$ & \underline{2.414}
& 80.07 \\

\mbox{SpikingResFormer}
& $\mathbf{92.74_{\pm0.64}}$ & 17.310
& $\underline{86.38_{\pm0.74}}$ & 17.310
& $65.83_{\pm3.82}$ & 17.309
& 81.65 \rule[-1.0ex]{0pt}{3.8ex} \\

\addlinespace[0.5pt]
\midrule

\mbox{mm-OscSpikeSSM}\rule[-0.8ex]{0pt}{3.2ex}
& $\underline{92.14_{\pm0.32}}$ & \textbf{0.182}$_{\scriptscriptstyle\downarrow\,95.11\times}$
& $\mathbf{90.02_{\pm0.52}}$ & \textbf{0.255}$_{\scriptscriptstyle\downarrow\,67.88\times}$
& $\mathbf{78.00_{\pm1.87}}$ & \textbf{0.138}$_{\scriptscriptstyle\downarrow\,125.42\times}$
& \textbf{86.72} \\

\addlinespace[0.5pt]

\bottomrule
\end{tabularx}%
}
\end{table*}

\begin{table}[t]

\centering

\caption{Core-component ablations
of mm-OscSpikeSSM on AOPHand. Accuracy is reported
as mean $\pm$ standard deviation across runs.
All variants retain the same surrounding
architecture and training protocol. The
underdamping-constraint ablation maintains
stable comparison dynamics.}
\label{tab:aophand_core_ablation}
\small
\setlength{\tabcolsep}{3pt}
\renewcommand{\arraystretch}{1.00}

\begin{tabular}{@{}lc@{}}
\toprule

\textbf{Configuration}
& \textbf{Accuracy (\%)} \\

\midrule

mm-OscSpikeSSM 
& $92.14_{\pm0.32}$ \\

w/o underdamping constraint
& $91.43_{\pm0.46}$ \\

w/o feedback
& $90.98_{\pm0.75}$ \\

w/o reset
& $90.27_{\pm0.68}$ \\

\bottomrule
\end{tabular}
\end{table}

\subsubsection{Performance on Google Soli}
\label{ssec:app:soli}
\subsubsubsection{Architecture}

\textbf{Range-Doppler Sequence Representation:}
Each Soli sample contains $T=40$ range-Doppler frames. Following the established Soli setting \citep{yin2021adaptive}, a single radar channel is retained and each frame is flattened into a feature vector $\mathbf{x}_t\in\mathbb{R}^{F}$, yielding $\mathbf{X}\in\mathbb{R}^{B\times T\times F}$ with $F=1024$. The range-Doppler sequence is passed directly to the temporal encoder without an additional feature extractor.

\textbf{Temporal Spiking State-Space Encoder:}
The sequence is processed causally by two stacked OscSpikeSSM layers, each with $256$ hidden units. At frame $t$, the representation therefore depends only on observations available up to that frame, while the oscillatory state dynamics accumulate temporal information over the gesture sequence. This retains the streaming nature of the Soli task while also preserving the temporal information over the course of the gesture.

\textbf{Temporal Classification Readout:}
The output of the final OscSpikeSSM layer is passed to a non-spiking leaky-integrator readout. For hidden representation $\mathbf{h}_t$, the readout evolves as
\begin{equation}
    \mathbf{r}_t = \mathbf{W}_{o}\mathbf{h}_t+\mathbf{b}_{o},\qquad
    \mathbf{u}_t =
    \boldsymbol{\alpha}\mathbf{u}_{t-1}
    +(1-\boldsymbol{\alpha})\mathbf{r}_t ,
\end{equation}
where $\boldsymbol{\alpha}$ is a learnable decay parameter and $\mathbf{u}_t$ provides the class logits at frame $t$. For whole-sequence classification, logits from the final eight frames are averaged to obtain the sequence-level prediction. The same output trajectory is also used for frame-level and early-recognition evaluation.

Relative to the recurrent SRNN formulation \citep{yin2021adaptive}, which uses recurrently connected LIF/ALIF neurons with adaptive membrane dynamics, the temporal encoder replaces first-order recurrent integration with second-order oscillatory state-space evolution. The resulting states capture decaying oscillatory responses across successive radar frames, providing a temporal mechanism suited to dynamic gesture motion while sparse spikes serve as the inter-layer representation. Unlike the reference Soli implementation, which trains separate networks for streaming and whole-sequence recognition, our temporal readout produces frame-wise logits throughout the gesture and uses the same output trajectory for the final sequence prediction, enabling both settings with a single trained model.

\subsubsubsection{Evaluation}
\label{sssec:app:evaluation_protocol}

\textbf{Evaluation Protocol:} We use the official Google Soli train-test split containing $1{,}386$ training and $1{,}364$ test sequences across $11$ gesture classes \citep{lien2016soli}. We follow the standard evaluation protocol adopted in the reference model \citep{yin2021adaptive}.

\textbf{Training Configuration:} The training settings are selected to get the best possible performance using an Optuna hyperparameter search and then fixed for the final experiments. The model is trained for $150$ epochs using AdamW with a batch size of $8$, learning rate $2.82\times10^{-3}$, and weight decay $3.00\times10^{-5}$. The spiking threshold and reset amount are set to $0.15$ and $0.10$, respectively, and gradients are clipped to a maximum norm of $2.0$. The training objective combines sequence-level and frame-level classification losses, both weighted by $1.0$, together with a spike-rate regularisation term weighted by $0.03$.

\textbf{Reference Models and Performance Metrics:} We compare against the CNN and CNN-LSTM baselines from the original Soli study \citep{lien2016soli} and the adaptive SRNN \citep{yin2021adaptive}. Sequence accuracy is used for complete-gesture classification, while frame-level accuracy characterises recognition during the gesture. Early-recognition performance is evaluated after observing $10$, $20$, $30$, and $40$ frames to measure how prediction accuracy evolves as additional radar observations become available.

\begin{table*}[t]
\centering
\caption{Gesture recognition performance on the Google Soli dataset.
Sequence accuracy measures complete-gesture classification, while frame
accuracy measures recognition at individual timesteps. Inference efficiency
comparison on the Soli dataset. Energy denotes the theoretical compute energy
per sample, while latency is the measured batch-1 wall-clock inference time on GPU.}
\label{tab:soli_results}
\vspace{2mm}

\small
\renewcommand{\arraystretch}{1.08}

\makebox[\textwidth][l]{%
\begin{minipage}[t]{0.35\textwidth}
\centering

\setlength{\tabcolsep}{4pt}
\begin{tabularx}{\linewidth}{
@{}
>{\raggedright\arraybackslash}p{0.36\linewidth}
>{\centering\arraybackslash}X
@{}
}
\toprule
\textbf{Model}
& \textbf{Sequence Acc. (\%)} \\
\midrule

CNN
& 77.7 \\

CNN+LSTM
& 87.2 \\

SRNN
& 91.9 \\

\midrule

\rowcolor{gray!15}
\textbf{Ours}
& $96.80 \pm 0.27$ \\

\bottomrule
\end{tabularx}

\end{minipage}
\hspace{0.04\textwidth}
%
\begin{minipage}[t]{0.638\textwidth}
\centering

\setlength{\tabcolsep}{3pt}
\begin{tabularx}{\linewidth}{
@{}
>{\raggedright\arraybackslash}p{0.105\textwidth}
>{\centering\arraybackslash}X
>{\centering\arraybackslash}X
>{\centering\arraybackslash}X
>{\centering\arraybackslash}X
@{}
}
\toprule

\textbf{Model}
& \shortstack{\textbf{Frame Acc.}\\\textbf{(\%)}}
& \shortstack{\textbf{Memory}\\\textbf{(MiB)} $\downarrow$}
& \shortstack{\textbf{Energy}\\\textbf{($\mu$J)} $\downarrow$}
& \shortstack{\textbf{Latency}\\\textbf{(ms)} $\downarrow$} \\

\midrule

LSTM
& 77.7
& 20.053
& 965.726
& 4.479 \\

ReLU
& 79.6
& 4.027
& 193.974
& 5.404 \\

SRNN
& 79.8
& 4.035
& 97.491
& 13.663 \\

\midrule

\rowcolor{gray!15}
\textbf{Ours}
& $78.36 \pm 0.51$
& 1.274
& 48.409
& 8.568 \\

\bottomrule
\end{tabularx}

\end{minipage}%
}

\end{table*}

\begin{table}[t]
    \centering
    \caption{Early gesture-recognition performance on Google Soli as
    progressively more radar frames are observed. Results are reported as
    mean $\pm$ standard deviation over five runs.}
    \vspace{2mm}
    \label{tab:soli_early_recognition}

    \setlength{\tabcolsep}{8pt}
    \renewcommand{\arraystretch}{1.08}

    \begin{tabular}{c c c c c}
        \toprule
        \textbf{Frames Observed}
        & $10$ & $20$ & $30$ & $40$ \\
        \midrule

        \textbf{Accuracy (\%)}
        & $62.00{\pm}0.49$
        & $83.48{\pm}1.07$
        & $94.28{\pm}0.43$
        & $95.09{\pm}0.40$ \\

        \bottomrule
    \end{tabular}
\end{table}

\paragraph{Results:} The sequence-level and computational-efficiency comparison with SRNN is discussed in the main text. Table~\ref{tab:soli_results} additionally shows that the proposed model achieves higher sequence accuracy than the CNN ($77.7\%$) and CNN-LSTM ($87.2\%$) baselines. At the frame level, it achieves $78.36\pm0.51\%$, outperforming LSTM ($77.7\%$) and remaining close to ReLU ($79.6\%$) and SRNN ($79.8\%$). The early-recognition results in Table~\ref{tab:soli_early_recognition} further show that accuracy increases from $62.00\pm0.49\%$ at $10$ frames to $83.48\pm1.07\%$ at $20$ frames and $94.28\pm0.43\%$ at $30$ frames, reaching $95.09\pm0.40\%$ at $40$ frames. This indicates that most gesture-discriminative information is captured before the complete sequence is observed.

\subsubsection{Radar based 3D Pose Estimation using Spiking SSM}

\label{ssec:app:mmvr}

\subsubsubsection{MMVR-OscSpikeSSM Architecture:} 
Given $T$ consecutive horizontal-depth and vertical-depth radar heatmaps, $\mathbf{X}_{\mathrm{hor}}\in \mathbb{R}^{B\times T\times W\times D}$ and $\mathbf{X}_{\mathrm{ver}}\in \mathbb{R}^{B\times T\times H\times D}$, the two views are independently projected using dual-view convolutional patch embeddings while preserving the temporal dimension. The resulting features, $\mathbf{F}_{\mathrm{hor}}^{(0)} =\mathcal{E}_{\mathrm{hor}}(\mathbf{X}_{\mathrm{hor}})$ and
$\mathbf{F}_{\mathrm{ver}}^{(0)} =\mathcal{E}_{\mathrm{ver}}(\mathbf{X}_{\mathrm{ver}})$, pass through a two-stage encoder, where each view is processed by RF-SpikingOSS blocks and then coupled through depth-aware cross-view fusion. The second stage operates at reduced spatial and depth resolution before the fused features are passed to the pose head.

\textbf{RF-SpikingOSS Block:} Given an input feature $\mathbf{F}\in\mathbb{R}^{B\times T\times S\times D\times C}$, where \(S\), \(D\), and \(C\) denote the spatial, depth, and channel dimensions, respectively, OscSpikeSSM processes the normalised input through two parallel branches. The heatmap branch consists of HM-SpkScan followed by HM-SFFN, whereas the spatio-temporal branch uses SpikingSTScan (Figure~\ref{fig:rf_spikingoss_architecture}) to model the feature tensor along its spatial and temporal dimensions. Their outputs are independently gated, concatenated, projected back to the original channel dimension, and combined with a residual connection. Both branches use an omnidirectional spiking scan along the principal radar axes: temporal, spatial, and depth, $\mathcal{D}=\{T^{+},T^{-},S^{+},S^{-},D^{+},D^{-}\}$, where $S=W$ for the horizontal view and $S=H$ for the vertical view. Each directional sequence is processed by a shared OscSpikeSSM core, after which the six outputs are concatenated and projected to recover the original feature dimension. This preserves the structured radar geometry while enabling information to propagate along each of its principal axes.

\textbf{Depth-Aware Cross-View Fusion:} Given {\small \(\mathbf{F}_{\mathrm{hor}}\in\mathbb{R}^{B\times T\times W'\times D'\times C}\)} and {\small \(\mathbf{F}_{\mathrm{ver}}\in\mathbb{R}^{B\times T\times H'\times D'\times C}\)},
the shared depth dimension is used for cross-view interaction. Each stream is spatially aggregated to obtain depth-aligned features, which are combined into a shared depth context, then projected back into the horizontal and vertical streams and added residually. This exchanges information across views while preserving their view-specific spatial structure.

\textbf{Weakly-Supervised Pose Decoding and Training:}
The final horizontal and vertical features are globally aggregated into a shared radar context and combined with $N_q$ learnable pose queries. Each query predicts an initial $J=17$ joint pose, $\widetilde{\mathbf{P}}_{i}=\sigma\!\left(\mathcal{H}_{\mathrm{init}}(\mathbf{q}_{i})\right)$, which is refined as $\widehat{\mathbf{P}}_{i}=\sigma\!\left(\sigma^{-1}(\widetilde{\mathbf{P}}_{i})+\mathcal{H}_{\mathrm{ref}}(\mathbf{q}_{i})\right)$, where \(\sigma(\cdot)\) denotes the element-wise sigmoid function and \(\sigma^{-1}(\cdot)\) its inverse logit transform, with a separate head assigning a confidence score to each query, and the refined prediction is used as the final 3D pose estimate. Training does not use fine-grained 3D keypoint supervision. Instead, the query whose predicted pose centroid is closest to the target 3D bounding-box centroid is selected, $q^{*}=\arg\min_{q}\|\mathbf{c}_{q}-\mathbf{c}_{\mathrm{GT}}\|_{2}$., where $\mathbf{c}_{q}$ is the centroid of the refined pose predicted by query $q$ and $\mathbf{c}_{\mathrm{GT}}$ is the target centroid. The matched pose is supervised by 3D box and centroid constraints, projected 2D keypoint and object keypoint similarity (OKS) losses, a weak bone-structure constraint, and query-confidence supervision. The overall objective is,
{
\(
\mathcal{L}
=
\lambda_{\mathrm{box}}\mathcal{L}_{\mathrm{box}}
+
\lambda_{\mathrm{gravity}}\mathcal{L}_{\mathrm{gravity}}
+
\lambda_{\mathrm{bone}}\mathcal{L}_{\mathrm{bone}}
+
\lambda_{\mathrm{kpt2D}}\mathcal{L}_{\mathrm{kpt2D}}
+
\lambda_{\mathrm{OKS}}\mathcal{L}_{\mathrm{OKS}}
+
\lambda_{\mathrm{conf}}\mathcal{L}_{\mathrm{conf}}
\).
}

\paragraph{Architectural Novelty:}
Our model addresses the same weakly supervised 3D pose-estimation setting as RAPTR \citep{kato2025raptr}, but differs in feature modelling, cross-view fusion, and pose decoding. Rather than using convolutional features followed by Transformer-based cross-view interaction and attention-based pose refinement, MMVR-OscSpikeSSM preserves the temporal, spatial, and depth axes of the horizontal and vertical radar views and processes them using multidirectional oscillatory-spiking SSM scans. Cross-view interaction is performed through their shared depth dimension: spatially aggregated, depth-aligned features are combined into a common context and projected residually back into both streams. Pose estimation is then performed from the fused radar representation using learnable pose queries that predict an initial 3D pose and a coordinate refinement, avoiding the deformable-attention pose-joint decoder used by RAPTR. The model also removes RAPTR's predefined 3D pose template; instead, the refined joints determine the enclosing 3D bounding box and centroid, while weak 3D geometric supervision, projected 2D keypoint/OKS losses, and a bone-structure constraint guide pose learning.

\paragraph{Comparison with Baseline Spiking SSM Models:}
We further adapt P-SpikeSSM \citep{bal2025pspikessm} to MMVR as MMVR-P-SpikeSSM baseline. Its original sequence backbone is retained, with only certain modifications in input encoding and output regression required for pose estimation. The horizontal and vertical heatmaps are combined into a single representation, and the four-frame input is arranged as a sequence of $1024$ tokens with feature dimension $256$. P-SpikeSSM retains its probabilistic spiking SSM formulation, using probabilistic spike generation to support parallelizable long-range sequence modelling. In contrast, MMVR-OscSpikeSSM preserves the horizontal and vertical heatmaps as separate structured streams and models their temporal, spatial, and depth dimensions through multidirectional spiking state-space scans. Their shared depth coordinate is used for explicit cross-view fusion, and the resulting representation is decoded using query-based 3D pose prediction and refinement rather than direct regression from a pooled token sequence. The comparison therefore isolates the contribution of radar-structured representation, axis-aware state-space modelling, depth-guided fusion, and structured pose decoding beyond the use of a general-purpose spiking SSM backbone.

\subsubsubsection{Evaluation}
\label{sssec:app:exp_protocol}

\textbf{Evaluation Protocol:} We evaluate the models on the P1S1 protocol of MMVR, comprising a single subject recorded in an open-space setting, and retain the official train, validation, and test partitions without re-splitting. The resulting split contains $86{,}579$ training, $10{,}538$ validation, and $10{,}785$ test samples. Each sample consists of $T=4$ synchronised horizontal-depth and vertical-depth radar frames with heatmap resolution $256\times128$. The radar sequences are used together with the available 2D keypoint and bounding-box annotations for weakly supervised 3D pose estimation. Fine-grained 3D keypoints are not used as training targets.

\textbf{Training Configuration:} MMVR-OscSpikeSSM uses an embedding dimension of $64$, two encoder stages with feature dimensions $(64,64)$ and one block per stage, patch size $4$, $N_q=10$ pose queries, and $J=17$ body joints. The spiking threshold and reset amount are both $0.25$. The model is optimised with AdamW using a learning rate of $2\times10^{-4}$, weight decay of $10^{-4}$, batch size $16$, gradient clipping at $0.05$, and bfloat16 mixed-precision training. The loss weights are $\lambda_{\mathrm{box}}=1$, $\lambda_{\mathrm{gravity}}=1$, $\lambda_{\mathrm{bone}}=0.05$, $\lambda_{\mathrm{kpt2D}}=0.001$, $\lambda_{\mathrm{OKS}}=0.001$, and $\lambda_{\mathrm{conf}}=0.1$.

\textbf{Reference Models:} We compare MMVR-OscSpikeSSM with RAPTR \citep{kato2025raptr} and the spiking SSM baselines MMVR-P-SpikeSSM \citep{bal2025pspikessm}. RAPTR serves as the attention-based reference for weakly supervised 3D pose estimation on MMVR, while MMVR-P-SpikeSSM is evaluated as direct-transfer spiking state-space baselines. Both use the same P1S1 split and four-frame protocol, with batch size $4$, learning rate $5\times10^{-4}$, and weight decay $10^{-2}$. To provide a consistent task interface, both are trained using the 3D bounding-box and gravity-centre constraints. These experiments, therefore, measure the direct applicability of the original spiking SSM backbones to MMVR rather than the effect of an MMVR-specific redesign.

\textbf{Pose Evaluation Measures:} Because MMVR does not provide fine-grained 3D keypoint ground truth for evaluation, MPJPE cannot be computed directly. Following the RAPTR evaluation protocol, we construct the enclosing 3D bounding box from the predicted $17$ joints and compare it with the target box. We report the Euclidean distance between the predicted and target box centres, as well as the absolute errors in the horizontal, vertical, and depth edge lengths. Normalised radar coordinates are converted to physical units using axis spans of $(5,5,8)$\,m, and all errors are reported in centimetres.

At the end of each epoch, the model is evaluated on the validation set using the composite score $\mathcal{S}_{\mathrm{val}} = e_{\mathrm{center}} + e_h + e_v + e_d$, where the four terms denote the centre-distance and horizontal, vertical, and depth edge-length errors, respectively. We followed the standard evaluation protocol adopted in the reference study \citep{kato2025raptr}.

\subsubsection{Performance on Ego-Centric Hand Pose Estimation}

\label{ssec:app:egohand}

\subsubsubsection{Architecture}

\textbf{Spatially Preserved Temporal Encoding:}
Given a radar sequence $\mathbf{X}_{r}\in\mathbb{R}^{B\times T\times C\times H\times W}$, where \(T\), \(C\), \(H\), and \(W\) denote the temporal, channel, height, and width dimensions, respectively, a factorized 3D convolutional embedding reduces the spatial resolution while preserving the temporal dimension. The resulting features are projected to $\mathbf{F}_{r}\in\mathbb{R}^{B\times T\times S\times D}$, with $S=8\times4=32$ spatial locations per frame. Learned spatial and temporal embeddings are added before temporal processing.

For each spatial location $s$, the sequence $\mathbf{F}_{r,:,s}\in\mathbb{R}^{B\times T\times D}$ is processed by a shared bidirectional OscSpikeSSM encoder. The same encoder parameters are reused across all locations, preserving the radar spatial structure while modelling temporal evolution independently at each position. The encoded features are combined with the corresponding input tokens through a residual connection.

\textbf{Wrist-Guided Spatial Context:} A higher-resolution radar feature map is processed by an auxiliary wrist-prior branch to provide explicit hand-localisation cues. A spatial probability distribution is used to estimate a coarse wrist location and a feature descriptor centred on the corresponding hand region. These descriptors are projected to the dense-token dimension and appended to the frame representation, providing localised hand context while retaining the broader spatial radar features. 

\textbf{IMU-Guided Radar Conditioning:} The synchronised IMU sequence $\mathbf{X}_{i}\in\mathbb{R}^{B\times T\times F}$ is processed by a temporal spiking SSM to capture motion information across frames. The resulting IMU representation conditions the dense radar tokens through feature-wise scaling and shifting,
\[
\widetilde{\mathbf{F}}_{r}
=
\mathbf{F}_{r}\left(1+\alpha\boldsymbol{\gamma}\right)
+\alpha\boldsymbol{\beta},
\]
where $\boldsymbol{\gamma}$ and $\boldsymbol{\beta}$ are predicted from the IMU features and $\alpha$ controls the modulation strength. A frame-level radar summary also interacts with the IMU representation to form a global motion context that is added back to the radar tokens. The IMU stream therefore provides both local feature conditioning and sequence-level motion information before query decoding.

\textbf{Structured Hand Prediction:} The refined hand queries are decoded into $21$-joint poses using a structured head. Rather than directly regressing all joint coordinates, the model predicts the wrist position together with the directions and lengths of the $20$ hand bones. Joints are reconstructed recursively as
\[
\mathbf{p}_{j}
=
\mathbf{p}_{\pi(j)}
+\ell_j\mathbf{d}_j,
\]
where $\pi(j)$ denotes the parent joint, $\mathbf{d}_j$ the predicted bone direction, and $\ell_j$ its length. A bounded residual is then added to each joint,
$\widehat{\mathbf{P}}=\mathbf{P}+\Delta\mathbf{P}$,
with the wrist residual fixed to zero to preserve the predicted root position. Each query additionally produces a hand-objectness score and an auxiliary gesture prediction used only during training.

\textbf{Sequence-Level Matching and Training Objective:} Multiple hand queries are matched to ground-truth trajectories over the complete sequence rather than independently per frame. For each query-hand pair, the matching cost combines 3D joint error, wrist localisation error, hand-objectness score, and inter-frame joint-motion differences, averaged over frames in which the hand is visible. When two hands are present, two distinct queries are selected by minimising the joint sequence-level cost, and the resulting assignments are retained across the sequence. Matched queries are supervised using 3D joint and wrist coordinates, relative-joint and bone constraints, and temporal velocity and acceleration losses. A focal objectness loss separates matched and unmatched queries, while the auxiliary wrist-prior branch is supervised using ground-truth wrist locations. Gesture classification and intermediate decoder predictions are also included. The overall objective is
\[
\mathcal{L}
=
\mathcal{L}_{\mathrm{pose}}
+\lambda_{\mathrm{obj}}\mathcal{L}_{\mathrm{obj}}
+\lambda_{\mathrm{gesture}}\mathcal{L}_{\mathrm{gesture}}
+\lambda_{\mathrm{prior}}\mathcal{L}_{\mathrm{wrist\text{-}prior}}
+\lambda_{\mathrm{aux}}\mathcal{L}_{\mathrm{aux}},
\]
where $\mathcal{L}_{\mathrm{pose}}$ groups the joint-coordinate, wrist, relative-joint, bone, velocity, and acceleration terms. The individual loss weights are specified in the experimental settings.

\subsubsubsection{Architectural Novelty}

A conventional state-space model operates on one-dimensional feature sequences and would require pooling or flattening the spatial radar representation for direct application to hand-pose estimation. Our architecture instead preserves spatial radar tokens and extends the OscSpikeSSM backbone to model radar, IMU, and hand-query dynamics while retaining the spatial and instance-level structure required for multi-hand pose estimation.

\noindent\textbf{(i) Multi-level spiking SSM processing:}
OscSpikeSSM is used at three levels: to model the temporal evolution of each spatial radar token, encode the synchronised IMU sequence, and refine each hand query across time. This separates the temporal modelling of radar evidence, motion cues, and hand-instance representations while retaining a common state-space formulation.

\noindent\textbf{(ii) Radar-specific spatial modelling:}
The radar encoder preserves a spatial token grid rather than reducing each frame to a single feature vector, allowing temporal modelling at individual radar locations. An auxiliary wrist-prior branch further extracts hand-localisation cues from a higher-resolution feature map and complements the dense radar representation during decoding.

\noindent\textbf{(iii) Motion-aware multimodal conditioning:}
Rather than directly concatenating IMU and radar features, the IMU sequence is encoded separately by OscSpikeSSM and used to condition the radar representation through feature modulation and global motion context. This incorporates inertial motion information while retaining radar as the primary source of spatial information.

\noindent\textbf{(iv) Instance-aware and structured pose decoding:}
Multiple hands are represented by learnable queries, each forming a hand hypothesis that is refined using its temporal trajectory and radar context. The final $21$-joint pose is estimated from the predicted wrist, bone directions, and bone lengths, followed by bounded joint corrections, providing an explicit hand-estimation prior rather than independently regressing all joint coordinates.

\subsubsubsection{Evaluation}
\label{sssec:app:eval_protocol}

\textbf{Evaluation Protocol:} We evaluate on the EgoHands dataset, which provides synchronised mmWave radar, IMU measurements, 3D hand keypoints, and gesture labels. Each recording is uniformly represented using $T=30$ frames, with up to two hands and $21$ joints per hand; a visibility mask handles single-hand sequences. The official split contains $4{,}151$ training and $1{,}055$ test sequences.  We followed the standard evaluation protocol adopted in the reference study \citep{lv2025egohand}.

\textbf{Training Configuration:} The model uses feature dimension $D=256$, an $8\times4$ radar grid, and $N_q=16$ hand queries. The frame-level pose decoder contains four layers followed by six global query-context layers with feed-forward dimension $768$. Radar and IMU temporal encoders use bidirectional OscSpikeSSM processing with threshold $0.30$ and reset amount $0.50$. Training is performed for over $700$ epochs using AdamW with learning rate $10^{-4}$, weight decay $5\times10^{-4}$, and a $5$-epoch warm-up. A batch size of $2$ with $16$ gradient-accumulation steps gives an effective batch size of $32$. OscSpikeSSM parameters use the same learning-rate scale as the rest of the network, query-decoder dropout is $0.15$, automatic mixed precision is disabled, and no explicit spike-rate regularisation is applied.

The loss weights are $1.0$ for coordinate, wrist, and wrist-relative pose terms; $0.20$ for the bone-vector term; $0.10$ for bone-length and velocity terms; and $0.02$ for acceleration. Objectness, gesture, wrist-prior, and auxiliary decoder losses are weighted by $0.10$, $0.20$, $0.20$, and $0.25$, respectively.

\textbf{Reference Model and Performance Metrics:} We compare against the mmEgoHand pose estimator as the task-specific reference. The primary metric is Mean Per Joint Position Error (MPJPE), reported in millimetres. For matched and visible hand trajectories, MPJPE is computed as the mean Euclidean distance between predicted and ground-truth 3D joint coordinates.


\subsubsection{Radar Signal Processing}
\label{ssec:app:radarsignalprocessing}

\begin{figure}[t]
    \centering
    \includegraphics[width=0.96\linewidth]{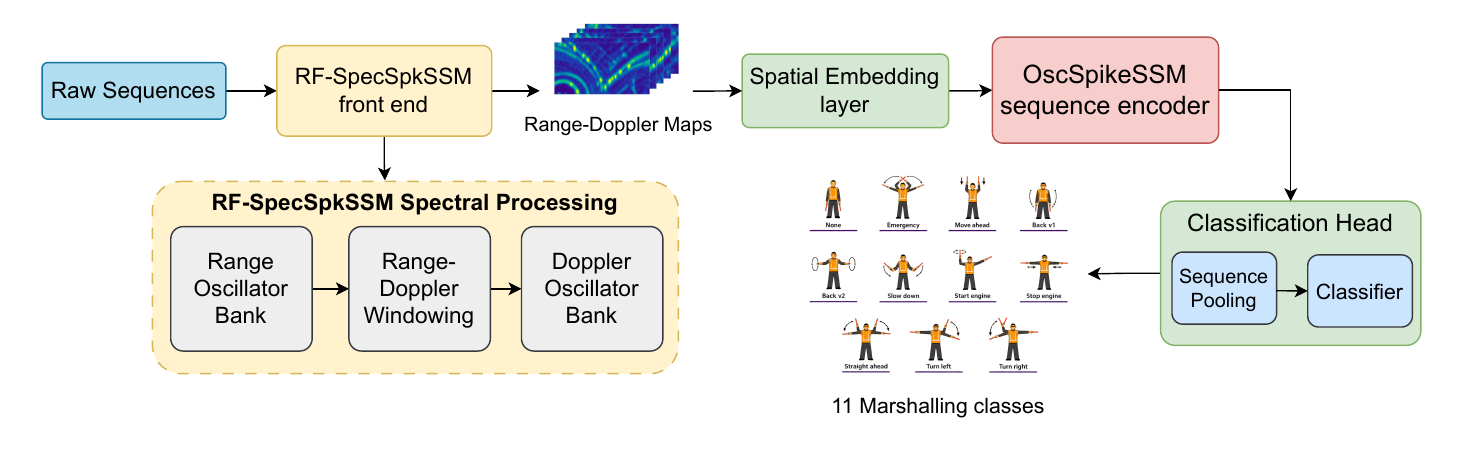}

    \caption{
    Overview of the RF-SpecSpkSSM radar signal-processing pipeline. Raw radar sequences are processed by the Spike-OSS front end, where range and Doppler oscillator banks replace the corresponding FFT stages to form range-Doppler maps. The maps are spatially embedded and processed by an OscSpikeSSM sequence encoder, followed by sequence pooling and classification into the $11$ aircraft-marshalling classes.
    }
    \label{fig:rf_specspkssm_pipeline}
\end{figure}

\subsubsubsection{Architecture}
\paragraph{Raw ADC Sequence Processing:} The model operates directly on raw radar segments $\mathbf{X}\in\mathbb{R}^{B\times960\times512}$, where each segment contains $960$ chirps with $512$ ADC samples per chirp. Fast-time DC removal and a Hann window are first applied independently to every chirp. Rather than computing a $512$-point range FFT, each chirp is passed through a range oscillator bank that directly produces the $41$ range coefficients retained by the downstream representation. The resulting complex range features are divided into $17$ overlapping slow-time windows of $192$ chirps with a hop of $48$. After slow-time DC removal and Hann windowing, a second oscillator bank replaces the Doppler FFT, directly producing $31$ Doppler coefficients for each retained range bin. The front end, therefore, maps the raw ADC segment to a sequence $\mathbf{X}_{\mathrm{RD}}\in \mathbb{R}^{B\times17\times1\times31\times41}$ without explicitly computing either the range or Doppler FFT. The selected dimensions correspond to the same physical range and velocity range as those used by the conventional preprocessing pipeline.

\paragraph{Oscillatory Spectral Bank:}
To replace the fixed Fourier transform while retaining the dynamics of OscSpikeSSM, we derive the spectral front end of RF-SpecSpkSSM from its underdamped oscillatory state-space dynamics. Each stable oscillatory mode can be represented by a discrete complex-conjugate pole, $p=\rho e^{\pm j\phi}$, which gives the recurrent update $\mathbf{z}_{n}=\rho e^{j\phi}\mathbf{z}_{n-1}+g\mathbf{x}_{n}$. Here, $\rho$ controls the state decay, $\phi$ determines the oscillation
frequency, and $g$ denotes the input gain. This representation preserves the oscillatory state-space principle of OscSpikeSSM while making each mode
directly interpretable as a frequency-selective channel.

For spectral processing, the oscillators are initialised at the required Fourier-bin frequencies, $\phi_m=2\pi m/N$, following the conventional frequency-bin organisation used in range-Doppler processing \citep{vermunt2024fmcw}. A bank of such oscillators is used to obtain only the range and Doppler coefficients required by the downstream representation. The formulation permits bounded frequency adaptation around these initialised bins; however, in the reported experiments, the oscillator frequencies are kept fixed to preserve the physical range-Doppler grid. The resulting range and Doppler oscillator banks therefore retain the physical organisation of the Fourier spectrum while replacing the fixed transform with recurrent OscSpikeSSM-derived spectral dynamics.

The spiking mechanism of OscSpikeSSM is also retained, but its interaction with the oscillatory state is modified for spectral accumulation. In OscSpikeSSM, reset and adaptation influence the subsequent state trajectory; for spectral estimation, such interruptions would disturb the coherent accumulation of phase and amplitude. RF-SpecSpkSSM therefore removes reset and adaptation from the spectral-state recurrence, allowing the continuous quadrature states to evolve without interruption. Bipolar residual spikes are instead generated from the difference between the continuous oscillator state and a separately reconstructed event state. These positive and negative events update the reconstruction pathway rather than resetting the underlying oscillator.

RF-SpecSpkSSM can therefore be viewed as a spectral specialisation of OscSpikeSSM. It retains the stable oscillatory dynamics and event-based
representation of the core model, while modifying the frequency parameterisation, reset behaviour, and adaptation mechanism for range-Doppler analysis. These changes allow the oscillator states to perform coherent frequency-selective accumulation without disrupting the underlying spectral trajectory.

\paragraph{Hybrid Spike-State Spectral Readout:}
The RF-SpecSpkSSM oscillator bank retains both the continuous state $\mathbf{z}_{\mathrm{state}}$ and its event-decoded approximation $\mathbf{z}_{\mathrm{spike}}$. Instead of fixing the spectral front end to either representation, the output is formed as $\mathbf{z}_{\mathrm{out}} =\alpha\mathbf{z}_{\mathrm{spike}} +(1-\alpha)\mathbf{z}_{\mathrm{state}}$, where $\alpha$ is learned independently for the range and Doppler banks. This
allows RF-SpecSpkSSM to determine how strongly each spectral transform should rely on the spike-coded representation. Spike generation is controlled by a
single bounded, learnable threshold for the range bank and another for the Doppler bank. The reconstruction quantum is kept fixed, while the thresholds
are initially held constant and released later during training. This separates the amount of event activity from the state reconstruction scale, allowing the
two spectral stages to learn different firing sensitivities.

\paragraph{Range-Doppler Map Formation:}
After the RF-SpecSpkSSM Doppler bank, the complex coefficients are converted to magnitude and scaled by the Doppler-window gain. A logarithmic compression
is applied, followed by normalisation over the complete $31\times41$ range-Doppler map. This produces the same spatial representation expected by
the downstream classifier, while the frequency coefficients themselves are generated by the RF-SpecSpkSSM oscillator banks rather than FFT operations.

\paragraph{Spiking SSM Gesture Encoder:} Each range-Doppler map is first encoded independently by a shared spatial encoder into a compact feature vector. The resulting sequence of spatial embeddings is then passed through an OscSpikeSSM stack, which models the temporal evolution of the radar signature across the $17$ range-Doppler observations. A deterministic leaky readout produces frame-level logits, and the later predictions are pooled to obtain the final sequence-level classification over the $11$ aircraft marshalling classes. The spatial encoder preserves the natural $31\times41$ range-Doppler geometry rather than resizing the maps to a fixed square resolution.

Overall, the architecture applies oscillatory state-space processing at two stages of the radar pipeline. RF-SpecSpkSSM replaces the conventional range
and Doppler transforms with frequency-selective oscillator banks, while the downstream OscSpikeSSM stack models the temporal evolution of the resulting
range-Doppler sequence. Both components are trained jointly with the final classification objective, yielding an end-to-end radar pipeline in which
spectral extraction and temporal modelling are optimised together.

\subsubsubsection{Architectural Novelty}

The proposed pipeline extends oscillatory spiking state-space modelling from temporal sequence processing to radar spectral processing. Its main architectural contributions are summarised below:

\noindent\textbf{(i) Spiking state-space spectral transform:}
Instead of using fixed FFT preprocessing, the underdamped dynamics of the OscSpikeSSM are specialised into frequency-selective oscillator banks. The oscillators are initialised at the required Fourier-bin frequencies and kept fixed in the reported experiments, while the remaining front-end parameters are learned from the task objective. This preserves the physical interpretation of the range and Doppler bins while incorporating the spectral transform into the trainable model.

\noindent\textbf{(ii) Non-disruptive spiking for spectral accumulation:}
The spiking mechanism is reformulated so that event generation does not perturb the underlying spectral state. This allows the oscillatory SSM to preserve coherent phase and amplitude accumulation while simultaneously maintaining a sparse event representation. Bipolar residual spikes track the continuous oscillator through a separate reconstruction pathway, and the spectral readout can combine the continuous and event-reconstructed states. Thus, spiking is incorporated into the spectral transform without interrupting the dynamics required for frequency-selective accumulation.

\noindent\textbf{(iii) Task-selective spectral computation:}
Rather than computing the full spectrum and subsequently retaining selected bins, the oscillator banks directly represent only the range and Doppler coefficients required by the downstream task. This yields a task-selective state-space spectral representation while preserving the physical range-Doppler organisation.

\noindent\textbf{(iv) Unified state-space processing from signal to sequence:}
The same oscillatory state-space principle is used at two stages of the pipeline: RF-SpecSpkSSM forms the range-Doppler representation from raw radar measurements, while the downstream OscSpikeSSM models its temporal evolution. Spectral feature formation and temporal sequence modelling are therefore integrated within a common state-space framework.

\subsubsubsection{Evaluation}
\label{sssec:app:experiment_settings}

\textbf{Evaluation Protocol:} We evaluate the proposed signal-processing architecture on Version~2 of the Aircraft Marshalling Signals dataset \citep{mueller2023aircraft} using only the radar modality. The task contains $11$ classes: ten aircraft-marshalling gestures and an additional \textit{none} class. Each sample contains $960$ radar chirps with $512$ ADC samples per chirp and is divided into $17$ overlapping windows of $192$ chirps with a hop of $48$. The retained range-Doppler region contains $41$ range bins spanning approximately $0$--$6$\,m and $31$ Doppler bins spanning $-7.5$ to $7.5$\,m/s. The split contains $13{,}320$ training and $962$ test samples. We followed the standard evaluation protocol adopted in the reference study \citep{vermunt2024fmcw}.

\textbf{Training Configuration:} The spectral front end uses $41$ range and $31$ Doppler oscillators with pole radius initialised to $\rho=0.999$. Their frequencies are initialised at the corresponding Fourier-bin frequencies and kept fixed during the reported experiments to preserve the physical range-Doppler grid. The hybrid continuous-spike readout uses a mixing coefficient initialised to $0.5$, and the front-end spike threshold is initialised to $0.05$.

Each range-Doppler map is projected to a $128$-dimensional representation and processed by two OscSpikeSSM layers with $512$ hidden units each. The neuronal threshold and reset amount are both $0.25$. Training is performed for $50$ epochs using AdamW with learning rates of $3\times10^{-4}$ for the classifier and $2\times10^{-5}$ for the spectral front end, weight decay $5\times10^{-4}$, and batch size $4$. Balanced class weights and label smoothing of $0.05$ are used. The objective combines sequence-level classification loss with an auxiliary late-sequence classification loss weighted by $0.10$, with no explicit spike-rate regularisation.

\textbf{Reference Configurations and Performance Metrics:} Following the original Aircraft Marshalling benchmark, we use the conventional FFT preprocessing as one of the reference configurations. Raw ADC segments are windowed and transformed using a chirp-wise range FFT followed by a Doppler FFT across chirps, after which the relevant range-Doppler region is retained for classification. We additionally compare against ResNet18, EfficientNet-B1, LeViT-128s, LeViT-128, and MogaNet Tiny as radar-classification baselines, together with the EfficientNet-B1 result reported by \citet{vermunt2024fmcw}. FFT-SpikingSSM provides the direct controlled comparison with RF-SpecSpkSSM, while the remaining models serve as external classification baselines. Sequence-level classification accuracy is used as the primary performance metric, with the final prediction obtained by averaging the logits over the last three temporal steps.

\end{document}